\documentclass[10pt,twocolumn,letterpaper]{article}

\usepackage[pagenumbers]{cvpr} %
\usepackage{comment}

\definecolor{cvprblue}{rgb}{0.21,0.49,0.74}
\usepackage[pagebackref,breaklinks,colorlinks,allcolors=cvprblue]{hyperref}

\def\confName{CVPR}
\def\confYear{2027}

\title{HArMo: Keypose-Guided Hand Articulated Motion Forecasting\texorpdfstring{\\}{ } in Egocentric Views}

\author{%
Ahmad Yehia\textsuperscript{1}\qquad
Kun Qian\textsuperscript{2}\qquad
Abduallah Mohamed\textsuperscript{1}\qquad
Christian Claudel\textsuperscript{1,}\setcounter{footnote}{1}\thanks{Corresponding author.}\\
{\normalsize\textsuperscript{1}The University of Texas at Austin\qquad\textsuperscript{2}Unity Technologies}\\
{\tt\small ahmad.yehia@utexas.edu, christian.claudel@utexas.edu, kun.qian@unity3d.com}
}
\hypersetup{pdftitle={HArMo: Keypose-Guided Hand Articulated Motion Forecasting in Egocentric Views},
  pdfauthor={Ahmad Yehia, Kun Qian, Abduallah Mohamed, Christian Claudel}}

\begin{document}
\maketitle
\begin{abstract}
Forecasting 5\,s of bimanual MANO motion from one egocentric frame and a caption supports mixed-reality assistance and robot learning.
However, VLM-based forecasters condition motion on VLM features or plan tokens, leaving the target location and scene geometry implicit.
Most also train end-to-end, allowing motion gradients to disturb the pretrained VLM.
We address these limitations with HArMo, which steers each hand toward image-grounded goal keyposes.
Step Tuning first trains a VLM Step Writer to generate hand steps.
Goal-Motion Training then freezes the writer and trains two modules on its Full-Token Memory, which retains all final-layer tokens.
Using this memory, the Keypose Head grounds goal keyposes in image patches, lifts them to 3D and predicts interaction states.
A flow-matching Motion Decoder then moves both hands toward these goals.
We further curate 417,288 bimanual manipulation windows (580\,h) from EgoDex, each labeled with a hand-specific caption, hand steps, goal keyposes and interaction states.
HArMo leads on all four in-domain metrics, achieving a best-of-8 MPJPE of 62.56\,mm, 23\% below the 15.4B-parameter Being-H0 and 28\% below EMPIRE.
It also generalizes zero-shot to HOT3D and HoloAssist, with 34\% and 31\% lower error than EMPIRE, respectively.
Ablations further show that freezing the Step Writer matters most and that the Keypose Head's gain increases with how far the hands move.
\end{abstract}    
\section{Introduction}
\label{sec:intro}

\makeatletter\global\@topnum\z@\makeatother
\begin{figure}[t]
\centering
\includegraphics[width=\linewidth]{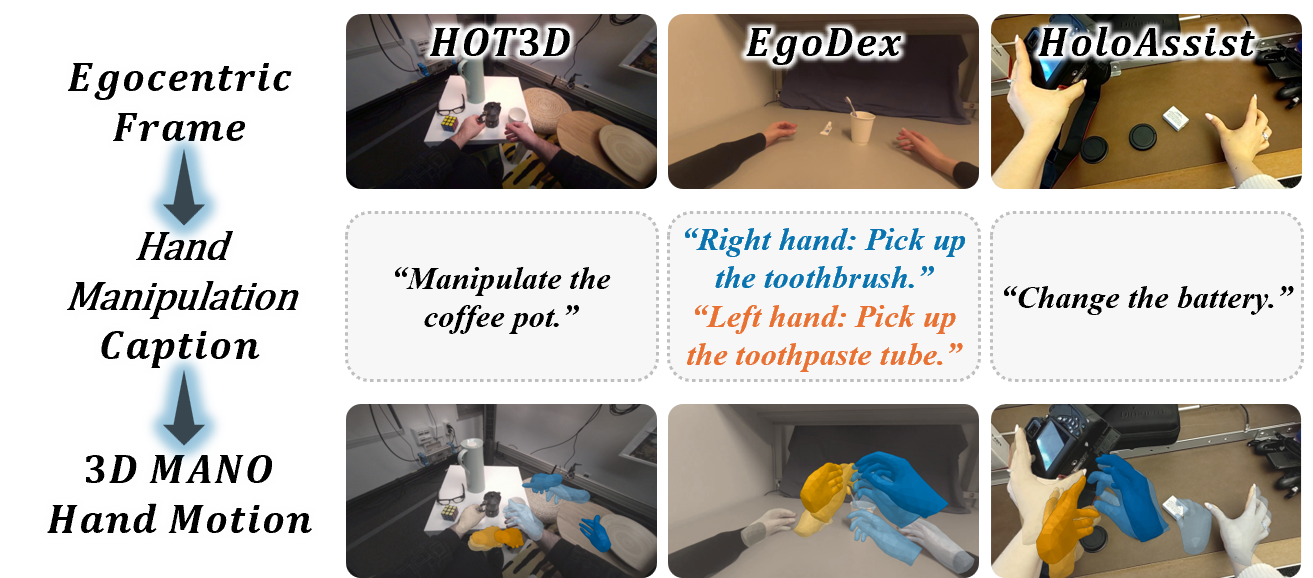}
\caption{From one egocentric frame and a hand manipulation caption, HArMo forecasts 5\,s of 3D MANO motion for both hands.}
\label{fig:intro}
\end{figure}

Egocentric video captures how people experience the world from their own viewpoint~\cite{grauman2022ego4d}, especially hand--object interactions (HOIs) that underpin everyday activities.
Forecasting the 3D motion of both hands (\cref{fig:intro}) helps mixed-reality assistants guide users through physical tasks~\cite{wang2023holoassist} and lets robots learn manipulation skills from human demonstrations~\cite{li2026vitra, zhou2026learning}.
However, forecasting hand motion from a first-person view remains challenging due to geometric and intent ambiguities.
Geometric ambiguity arises from viewpoint changes caused by head motion, hands leaving the field of view~\cite{hatano2025egoh4}, and mutual occlusions between hands and objects~\cite{zhou2026megohand}.
Moreover, intent remains ambiguous because a single observation can lead to multiple plausible future interactions~\cite{li2026vitra}.

Early HOI synthesis methods generate plausible motion from a given 3D object mesh~\cite{cha2024text2hoi, christen2024diffh2o}, and some further require the object trajectory~\cite{zhang2025bimart}.
However, egocentric videos rarely provide such object models, which limits these methods and their generalization to unseen objects~\cite{zhou2026megohand}.
To overcome this limitation, recent approaches eliminate the need for object meshes and condition on a single RGB view, but still rely on auxiliary inputs.
For instance, SIGHT~\cite{gavryushin2025sight} retrieves the most similar object mesh from a database, assuming that a matching shape is available, while LatentAct~\cite{prakash2025latentact} and CoherentHand~\cite{boote2026coherenthand} require a 3D contact point with a complex contact-map pipeline.
In all cases, the interaction target is supplied instead of being predicted from the observed scene, restricting their real-world applicability.
To relate a described action to the observed scene, recent forecasting models have since shifted to vision--language models (VLMs) pretrained at scale.
MEgoHand~\cite{zhou2026megohand} combines VLM features with monocular depth to generate right-hand MANO motion only with flow matching, while VITRA~\cite{li2026vitra} uses a single VLM representation to generate two-hand motion through diffusion.
Similarly, EgoMAN~\cite{chen2026egoman} predicts stage-aware 6-DoF wrist waypoints from the egocentric frame, past motion, and intent to guide flow-matching trajectory generation.
Being-H0~\cite{luo2025beingh0} autoregressively predicts discrete hand-motion tokens with a large end-to-end VLM, whereas EMPIRE~\cite{wang2026empire} tunes a VLM to write per-hand plans, holds it fixed, and conditions a flow-matching diffusion transformer (DiT) on the plan-token states.

Despite this progress, these VLM-based methods face two limitations.
First, these methods link the VLM to the motion model through implicit features, which limits generalization and interpretability, or through wrist coordinates regressed from the VLM hidden states~\cite{chen2026egoman}.
Even with an explicit text plan, as in EMPIRE~\cite{wang2026empire}, the motion model reads the scene only through the hidden states of the plan tokens, leaving the target location and scene geometry indirectly represented.
In all cases, the motion model must infer each target from VLM representations, although VLMs struggle to point at precise image locations and to reason about metric 3D distances~\cite{yuan2024robopoint}.
Second, most of these methods use end-to-end training in which motion-loss gradients update both the VLM and the motion generator, and consequently the motion model must follow conditioning features that keep changing~\cite{wang2026empire}.
Moreover, these updates can erode pretrained vision--language knowledge~\cite{driess2025ki}, and joint training with language and motion objectives can destabilize the process~\cite{chen2026egoman}.
These limitations call for a VLM that motion training leaves unchanged and an explicit, image-grounded goal keypose that tells each hand where to go in the scene and in which interaction state to arrive.

To tackle these challenges, we propose \textbf{HArMo}, a multimodal framework that forecasts the 3D motion of both hands from a single egocentric RGB frame, the camera field of view, the current pose of both hands, and a short action caption.
HArMo trains in two stages, in which Step Tuning first trains the \emph{Step Writer} to write short hand steps.
Goal-Motion Training then trains the \emph{Keypose Head} and the \emph{Motion Decoder} while the \emph{Step Writer} stays frozen~\cite{driess2025ki}.
The \emph{Keypose Head} predicts the goal keyposes of each hand at the midpoint and end of the forecast, each with an interaction state such as grasp or release.
For an in-view goal, the head selects one image patch of the memory and predicts its depth, and for an out-of-view goal it instead predicts a Gaussian over the 3D offset from the current wrist.
Finally, the goal keyposes condition the \emph{Motion Decoder}, a flow-matching DiT that generates the fully articulated MANO motion of both hands~\cite{lipman2023flow, peebles2023scalable}.
Sampling different goal keyposes yields several plausible futures for one frame~\cite{mangalam2021ynet}, and the gain from these goals grows with how far the hands move.

Our contributions are as follows:
\begin{itemize}
\item We propose HArMo, a goal-keypose framework that forecasts fully articulated MANO motion for both hands.
For in-view targets, its \emph{Keypose Head} selects goal patches for each hand from the memory image tokens and predicts their depths, and these image-grounded goal keyposes then guide the \emph{Motion Decoder}.

\item To ground these goals, we introduce the Full-Token Memory, which passes all final-layer tokens of the frozen Step Writer to both motion modules.
Its image and depth tokens serve as patch keys for goal selection, while the full memory gives both modules scene geometry and task context beyond the steps.

\item Finally, we curate a large-scale corpus of 417,288 bimanual manipulation windows (62.6M frames) from EgoDex~\cite{hoque2026egodex}, each labeled with a hand-specific caption, hand steps, goal keyposes and interaction states. 
HArMo lowers the best-of-8 MPJPE on EgoDex to 62.56\,mm, 23\% below the 15.4B-parameter Being-H0~\cite{luo2025beingh0} and 28\% below the closest baseline EMPIRE~\cite{wang2026empire}, and it generalizes zero-shot to HOT3D~\cite{banerjee2025hot3d} and HoloAssist~\cite{wang2023holoassist} with 34\% and 31\% lower error than EMPIRE~\cite{wang2026empire}.

\end{itemize}

\section{Related Work}
\label{sec:related}

\noindent\textbf{Hand motion forecasting and synthesis.}
Egocentric hand forecasting methods predict future motion from past observations as 2D trajectories~\cite{liu2022hotspots,ma2025diffip2d} or 3D paths of hand centers or selected joints~\cite{bao2023usst,ma2026unihand}.
In parallel, HOI synthesis generates articulated hand motion from text and a given 3D object mesh~\cite{cha2024text2hoi,christen2024diffh2o} or from the mesh and the full object trajectory~\cite{zhang2025bimart}.
To reduce dependence on supplied meshes, SIGHT~\cite{gavryushin2025sight} retrieves a mesh matching the input image from a database, while LatentAct~\cite{prakash2025latentact} and CoherentHand~\cite{boote2026coherenthand} instead remove the mesh requirement but still require a 3D contact point.
More recently, pretrained VLM-based approaches have been used to guide hand-motion generation, where VITRA~\cite{li2026vitra} and EgoVLA~\cite{yang2025egovla} learn from human videos to predict short chunks of bimanual MANO motion and Being-H0~\cite{luo2025beingh0} generates discrete hand-motion tokens autoregressively.
Moreover, MEgoHand~\cite{zhou2026megohand} incorporates a monocular depth estimator into its VLM and uses flow matching to generate right-hand MANO motion.
EgoMAN~\cite{chen2026egoman} uses stage-aware waypoints to forecast 6-DoF trajectories of both wrists without finger articulation.
While VITRA and EgoMAN jointly fine-tune their VLMs and motion models, EMPIRE~\cite{wang2026empire} freezes its VLM after tuning it to write per-hand plans and conditions a flow-matching DiT only on the plan-token hidden states.
HArMo likewise freezes its VLM, the \emph{Step Writer}, during Goal-Motion Training, but its \emph{Full-Token Memory} keeps the final-layer tokens of all inputs including image and depth, letting the \emph{Keypose Head} and \emph{Motion Decoder} read the scene geometry directly and not only through the hand steps.

\noindent\textbf{Explicit targets for hand motion.}
Most egocentric forecasting models map the observation to motion without an explicit 3D target for each hand~\cite{bao2023usst, hatano2025egoh4, prakash2025forehand4d, zhou2026megohand, li2026vitra}, and EMPIRE~\cite{wang2026empire} adds a text plan but no targets.
When targets exist, they are often given as input.
LatentAct~\cite{prakash2025latentact} and CoherentHand~\cite{boote2026coherenthand} take a 3D contact point, and DiffH2O~\cite{christen2024diffh2o} can guide the hand toward a given target grasp.
Similarly, concurrent Gaze2HOI~\cite{ma2026gaze2hoi} uses gaze and given object point clouds to predict contact fields and a placement goal for put-down actions.
Without object models, predicted targets are often 2D or lack locations.
OCT~\cite{liu2022hotspots} and Diff-IP2D~\cite{ma2025diffip2d} predict 2D interaction hotspots with the hand path, while Uni-Hand~\cite{ma2026unihand} predicts binary contact states without specifying target locations.
EgoMAN~\cite{chen2026egoman} regresses its 3D wrist waypoints from VLM tokens rather than locating them in the image.
Robot manipulation, in contrast, shows the value of explicit goals.
PerAct~\cite{shridhar2022peract} and RVT~\cite{goyal2023rvt} predict the next end-effector pose with the gripper state and leave the motion between keyframes to a planner, which ChainedDiffuser~\cite{xian2023chaineddiffuser} replaces with a trajectory diffuser that connects the predicted keyposes.
Closer to our setting, RoboPoint~\cite{yuan2024robopoint} lifts predicted image points into 3D using depth.
Inspired by these approaches, the \emph{Keypose Head} of HArMo predicts goal keyposes for both hands, each a target wrist position with an interaction state.
Specifically, it lifts in-view goals from selected image patches to 3D using predicted depth, while predicting out-of-view goals as offsets from the current wrist.
These predicted goals then guide the \emph{Motion Decoder} to generate fully articulated motion for both hands without externally supplied targets.

\providecommand{\MID}{\textsc{mid}}
\providecommand{\END}{\textsc{end}}
\providecommand{\sg}{\operatorname{sg}}

\section{Method}
\label{sec:method}
\begin{figure*}[t]
\centering
\includegraphics[width=\textwidth]{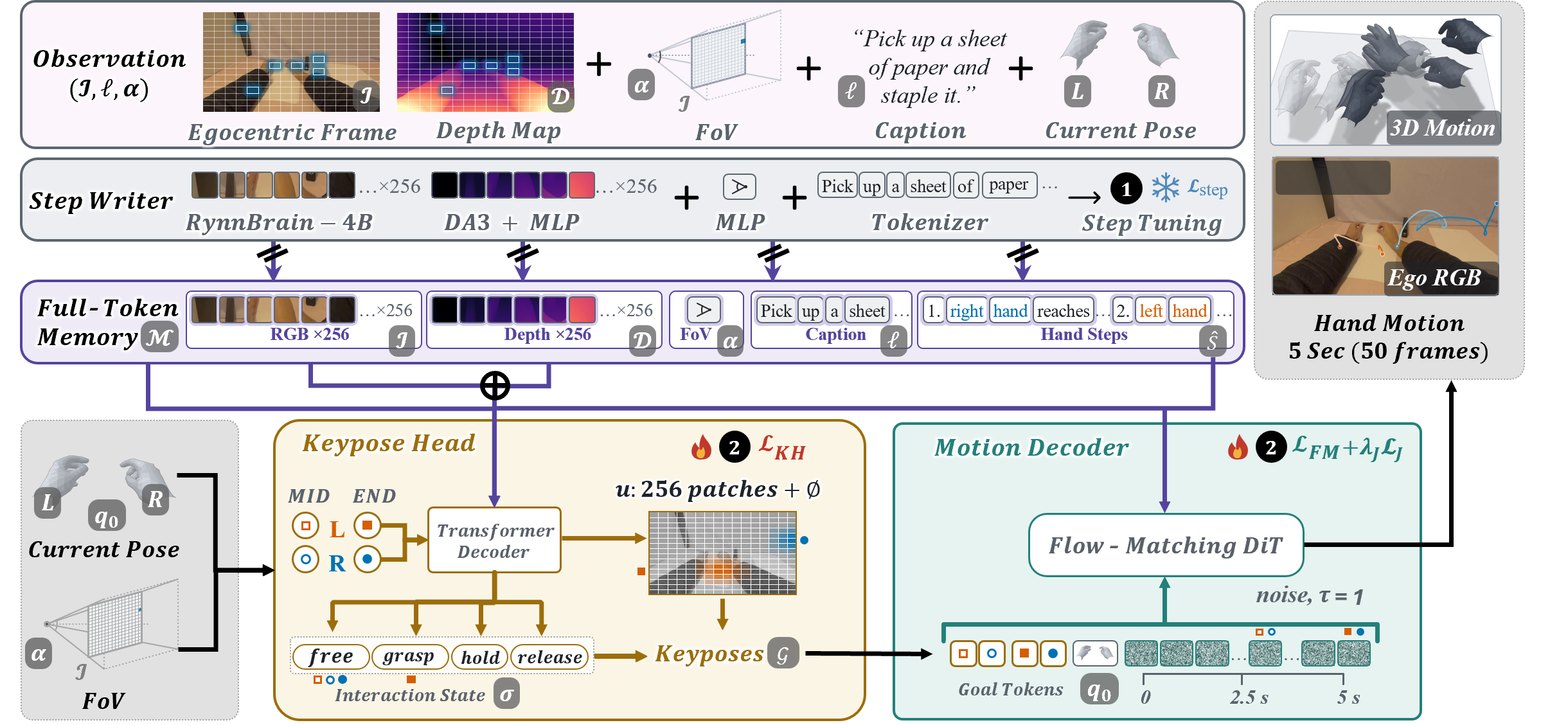}
\caption{\textbf{Overview of HArMo.} Stage~1 (top) tunes the Step Writer to write hand steps $\hat S$ from $(\mathcal{I},\ell,\boldsymbol{\alpha})$. Stage~2 (bottom) freezes it and trains the Keypose Head and the Motion Decoder on the Full-Token Memory $\mathcal{M}$, which keeps every final-layer token and not only the step tokens. The Keypose Head grounds goal keyposes $\mathcal{G}$ in image patches with depth and an interaction state, and the Motion Decoder turns them into 5\,s of MANO motion $\hat{\mathbf{X}}$ for both hands. $^\dagger$Renders are illustrative.}
\label{fig:framework}
\end{figure*}

As illustrated in \cref{fig:framework}, \textbf{HArMo} forecasts articulated bimanual hand motion in two training stages.
Stage~1 trains the \textbf{Step Writer} to write hand steps.
Stage~2 trains the \textbf{Keypose Head} to ground goal keyposes in image patches and the \textbf{Motion Decoder} to generate the motion of both hands toward them.
Unlike prior work that restricts VLM conditioning to step tokens~\cite{wang2026empire}, HArMo gives the Motion Decoder explicit image-grounded goals and access to all Step Writer token representations through the \textbf{Full-Token Memory}.
The supplementary material details each part.

\subsection{Problem Formulation}
\label{sec:method:problem}

\paragraph{Task definition.}
HArMo takes one egocentric RGB frame $\mathcal{I}$, the field-of-view angles $\boldsymbol{\alpha}=(\alpha_x,\alpha_y)$ of its camera, a short caption $\ell$ and the current pose $\mathbf{q}_0$ of both hands at frame $t{=}0$.
For each hand $h\in\{\mathrm{L},\mathrm{R}\}$, the pose at frame $t$ holds the wrist position $\mathbf{p}^h_t$ and rotation $\mathbf{R}^h_t$ in the camera frame of $\mathcal{I}$ and the rotation matrices $\boldsymbol{\theta}^h_t$ of the 15 finger joints of MANO~\cite{romero2022mano}, which maps the pose to 21 joints $\mathbf{J}^h_t$.
HArMo forecasts the motion $\mathbf{X}=(\mathbf{x}_1,\dots,\mathbf{x}_T)$ of both hands over the next $T{=}50$ frames (5\,s at 10\,fps).
Each hand moves relative to its current pose,
\begin{equation}
\mathbf{x}^h_t=\big(\mathbf{p}^h_t-\mathbf{p}^h_0,\;\rho(\mathbf{R}^h_t\mathbf{R}^{h\top}_0),\;\eta(\boldsymbol{\theta}^h_t\boldsymbol{\theta}^{h\top}_0)\big),
\label{eq:action}
\end{equation}
where $\rho$ gives a rotation vector, $\eta$ gives the $xyz$ Euler angles of the 15 finger rotations and $\mathbf{x}_t=(\mathbf{x}^{\mathrm{L}}_t,\mathbf{x}^{\mathrm{R}}_t)\in\mathbb{R}^{102}$ stacks both hands.
We write $\mathbf{X}^\star$ for the ground-truth motion and $\hat{\mathbf{X}}$ for a forecast, and a binary mask $\mathbf{U}$ marks the annotated frames of each hand.
A VLM writes $\ell$ and the ground-truth hand steps $S^\star$ from the video of the forecast window.
The Motion Decoder also reads $\mathbf{U}$ at test time, which tells it when the annotation of each hand ends.

\paragraph{Model Decomposition.}

HArMo links the caption to the motion through hand steps $S$, a short list of sub-actions in text, and four goal keyposes $\mathcal{G}$, the targets of each hand at two goal times,
\begin{equation}
\begin{aligned}
p(\mathbf{X}\mid\mathcal{I},\ell,\boldsymbol{\alpha},\mathbf{q}_0)
={}&\textstyle\sum_{S}\,p_\omega(S\mid\mathcal{I},\ell,\boldsymbol{\alpha})\\
&\times\mathbb{E}_{\mathcal{G}\sim p_\psi(\cdot\mid\mathcal{M}_S,\mathbf{q}_0,\boldsymbol{\alpha})}\\
&\quad p_\xi(\mathbf{X}\mid\mathcal{M}_S,\mathcal{G},\mathbf{q}_0),
\end{aligned}
\label{eq:factor}
\end{equation}
where the Step Writer $p_\omega$, the Keypose Head $p_\psi$ and the Motion Decoder $p_\xi$ have parameters $\omega$, $\psi$ and $\xi$.
The Full-Token Memory $\mathcal{M}_S$ holds the final-layer states of the Step Writer for the inputs and $S$, and we omit $\mathbf{U}$ for simplicity.
At inference, the greedy hand steps $\hat S$ stand in for the sum over $S$.
HArMo training has two stages~\cite{wang2026empire}.
Step Tuning (Stage~1) first trains $p_\omega$, and Goal-Motion Training (Stage~2) then freezes it and trains $p_\psi$ and $p_\xi$ together on the written hand steps $\hat S$, which are closer to inference than $S^\star$.

\subsection{Stage 1: Step Tuning}
\label{sec:method:stage1}
\label{sec:method:stepwriter}

\paragraph{Step Writer.}
The Step Writer is RynnBrain-4B~\cite{dang2026rynnbrain}, a Qwen3-VL-4B~\cite{bai2025qwen3vl} model further trained for egocentric understanding and spatiotemporal localization.
Its prefix $\mathbf{C}=[\mathbf{C}^{\mathcal{I}};\mathbf{C}^{\mathcal{D}};\mathbf{C}^\ell;\mathbf{C}^\alpha]$ holds 256 visual tokens of the $512{\times}512$ frame $\mathcal{I}$ on a $16{\times}16$ patch grid, one depth token per patch from Depth Anything~3~\cite{lin2026da3}, the caption tokens and one token of $\boldsymbol{\alpha}$.
Given $\mathbf{C}$, it writes the hand steps $S$, a numbered list that gives each sub-action its hand, verb and object.

\paragraph{Step loss.}
Step Tuning trains the Step Writer with the next-token loss $\mathcal{L}_{\mathrm{step}}=-\sum_i\log p_\omega(S^\star_i\mid\mathbf{C},S^\star_{<i})$ over the tokens $S^\star_i$ of the ground-truth hand steps.
The tuned Step Writer then writes the hand steps $\hat S$ of every window by greedy decoding.

\subsection{Stage 2: Goal-Motion Training}
\label{sec:method:stage2}
\label{sec:method:train}

\paragraph{Full-Token Memory.}
\label{sec:method:memory}
The hand steps do not say where the objects are or how far they are from the camera, and modules that read only the step tokens~\cite{wang2026empire} would receive this geometry solely through states trained to predict words.
The Full-Token Memory $\mathcal{M}=\mathcal{M}_{\hat S}=f_\omega(\mathbf{C},\hat S)$ therefore keeps every final-layer state of the frozen Step Writer $f_\omega$, including the RGB token $\mathcal{M}^{\mathcal{I}}_j$ and the depth token $\mathcal{M}^{\mathcal{D}}_j$ of each patch $j$.

\paragraph{Goal keyposes.}
\label{sec:method:where}
\label{sec:method:keypose}
The Keypose Head predicts four goal keyposes $\mathcal{G}=(g^h_m)$, one per hand $h$ and goal time $m\in\{\MID,\END\}$.
The goal frame $t^h_{\END}$ is the last frame that $\mathbf{U}$ marks for hand $h$, and $t^h_{\MID}=\lceil t^h_{\END}/2\rceil$.
Each goal keypose $g=(u,\boldsymbol{\Delta},\sigma)$ holds a location $u\in\{1,\dots,256\}\cup\{\varnothing\}$ on the patch grid, the offset $\boldsymbol{\Delta}$ of the goal wrist from $\mathbf{p}^h_0$ and an interaction state $\sigma$.
The outside class $\varnothing$ marks a goal wrist out of view.

\paragraph{Interaction state.}
A step such as ``grasp the cup'' does not say when the grasp happens.
At $t^h_{\MID}$, the hand may still be reaching with open fingers or may already be closed on the cup, and the interaction state gives the Motion Decoder this cue at the goal time.
As our training data have no contact labels, we derive coarse interaction states from hand closure, and a hand counts as closed ($b{=}1$) when its fingertips are near its palm (threshold in the supplementary material).
The pair $(b^h_0,b^h_{t^h_m})$ then gives \textit{free}, \textit{grasp}, \textit{hold} or \textit{release}.
Since $b^h_0$ is observed, we mask the two states inconsistent with it, and the Keypose Head thus effectively predicts closure at $t^h_m$.

\paragraph{Patch scoring.}
Since every patch keeps its own tokens in $\mathcal{M}$, the Keypose Head treats the goal location as a class over patches.
A class distribution keeps several candidate targets at once, as in keyframe-based manipulation~\cite{shridhar2022peract,goyal2023rvt} and goal-conditioned forecasting~\cite{mangalam2021ynet}.
A two-layer transformer turns four learned queries into one output $\mathbf{o}$ per goal keypose by attending to $\mathbf{q}_0$, $\boldsymbol{\alpha}$ and $\mathcal{M}$.
Each output scores every patch $j$ against a key $\mathbf{k}_j$ projected from $\mathcal{M}^{\mathcal{I}}_j$ and $\mathcal{M}^{\mathcal{D}}_j$ and adds one logit for the outside class,
\begin{equation}
p_\psi(u\mid\mathbf{o})=\mathrm{softmax}\big(\mathbf{o}^{\top}\mathbf{k}_1,\dots,\mathbf{o}^{\top}\mathbf{k}_{256},\,\mathbf{w}_\varnothing^{\top}\mathbf{o}\big)_u,
\label{eq:location}
\end{equation}
where $\mathbf{w}_\varnothing$ is learned.
A small MLP on $[\mathbf{o},\mathbf{k}_j]$ predicts the image point $\hat{\mathbf{y}}_j$ of the goal wrist inside patch $j$ and its depth $\hat z_j$, and $\mathbf{o}$ also gives the state distribution $p_\psi(\sigma\mid\mathbf{o})$ and a Gaussian $\mathcal{N}(\boldsymbol{\mu},\boldsymbol{\Sigma})$ over $\boldsymbol{\Delta}$ for goal wrists out of view.

\paragraph{Lifting to 3D.}
A patch $u$ gives the goal wrist by inverting the pinhole projection at the predicted depth,
\begin{equation}
\hat{\mathbf{p}}_u=\hat z_u\big((2\hat y_{u,1}-1)\tan\tfrac{\alpha_x}{2},\,(2\hat y_{u,2}-1)\tan\tfrac{\alpha_y}{2},\,1\big)^{\!\top},
\label{eq:lift}
\end{equation}
where $\hat{\mathbf{y}}_u\in[0,1]^2$ is in normalized image coordinates with the principal point at the center (\cref{sec:dataset}).
An in-view goal keypose gives the offset $\hat{\boldsymbol{\Delta}}=\hat{\mathbf{p}}_u-\mathbf{p}^h_0$, while an outside one draws $\hat{\boldsymbol{\Delta}}$ from $\mathcal{N}(\boldsymbol{\mu},\boldsymbol{\Sigma})$.

\paragraph{Keypose loss.}
The loss $\mathcal{L}_{\mathrm{KH}}$ applies cross-entropy to the ground-truth state $\sigma^\star$ and location $u^\star$, which is the patch of the ground-truth goal wrist or $\varnothing$.
For an in-view goal wrist, it adds an L1 loss on the point and the log depth at $u^\star$.
The Gaussian $\beta$-NLL~\cite{seitzer2022pitfalls} supervises $\mathcal{N}(\boldsymbol{\mu},\boldsymbol{\Sigma})$ at the ground-truth offset $\boldsymbol{\Delta}^\star=\mathbf{p}^h_{t^h_m}-\mathbf{p}^h_0$.

\paragraph{Motion Decoder.}
\label{sec:method:how}
\label{sec:method:decoder}
The Motion Decoder is a flow-matching DiT~\cite{peebles2023dit} velocity network $\mathbf{v}_\xi$.
Its input is a sequence of four goal tokens, one current-pose token and $T$ noisy motion tokens that also carry their rows of $\mathbf{U}$.
Each goal token describes one goal keypose by its offset, state and in-view flag, and learned embeddings tell which hand, goal time and frame $t^h_m$ it belongs to.
Under causal self-attention, every motion token sees all five condition tokens~\cite{li2026vitra,wang2026empire}.
Every block also cross-attends to the whole Full-Token Memory, which gives each motion token direct access to the image, depth and step tokens.

\paragraph{Motion loss.}
We train $\mathbf{v}_\xi$ by flow matching~\cite{lipman2023flow} on the linear path from the ground-truth motion to noise.
We also supervise the joints of its clean-motion estimate $\hat{\mathbf{X}}^\tau$, as in the geometric losses of MDM~\cite{tevet2023mdm},
\begin{align}
&\mathbf{X}^\tau=(1-\tau)\,\mathbf{X}^\star+\tau\boldsymbol{\epsilon},\qquad
\hat{\mathbf{X}}^\tau=\mathbf{X}^\tau-\tau\hat{\mathbf{v}},\notag\\
&\mathcal{L}_{\mathrm{FM}}=\mathbb{E}_{\tau,\boldsymbol{\epsilon}}\big\|\hat{\mathbf{v}}-(\boldsymbol{\epsilon}-\mathbf{X}^\star)\big\|_{\mathbf{U}}^2,\label{eq:fm}\\
&\mathcal{L}_{\mathrm{J}}=\mathbb{E}_{\tau,\boldsymbol{\epsilon}}\tfrac{1}{|\mathcal{A}|}\textstyle\sum_{(t,h,n)\in\mathcal{A}}\big\|\hat{\mathbf{J}}^h_{t,n}-\mathbf{J}^{h\star}_{t,n}\big\|_2,\label{eq:joint}
\end{align}
where $\boldsymbol{\epsilon}\sim\mathcal{N}(\mathbf{0},\mathbf{I})$ is the noise at flow time $\tau{=}1$~\cite{esser2024scaling} and $\hat{\mathbf{v}}=\mathbf{v}_\xi(\mathbf{X}^\tau,\tau,\mathcal{M},\mathcal{G},\mathbf{q}_0,\mathbf{U})$.
The norm $\|\cdot\|_{\mathbf{U}}$ averages the squared error over the annotated frames, separately for the wrist and the fingers of each hand.
MANO gives the joints $\hat{\mathbf{J}}$ of $\hat{\mathbf{X}}^\tau$ and $\mathbf{J}^\star$ of $\mathbf{X}^\star$ from $\mathbf{q}_0$, and $\mathcal{A}$ holds the 21 joints of every annotated frame and hand.
The total loss is $\mathcal{L}=\mathcal{L}_{\mathrm{FM}}+\lambda_{\mathrm{J}}\mathcal{L}_{\mathrm{J}}+\mathcal{L}_{\mathrm{KH}}$, where $\lambda_{\mathrm{J}}$ balances the joint and flow gradients as detailed in the supplementary material.

\paragraph{Goal inputs.}
Since the Motion Decoder meets predicted goal keyposes at inference~\cite{chen2026egoman,mangalam2020pecnet}, we first train it on noised ground-truth goal keyposes and then on gradient-free samples of the Keypose Head.
In both phases, 15\% of the training samples receive no goal keyposes, which trains the goal-free input $\mathcal{G}_\varnothing$.

\paragraph{Goal-guided sampling.}
At inference, the Step Writer and the Keypose Head run once.
Each forecast samples its own goal keyposes from $p_\psi$, which gives the forecasts most of their diversity~\cite{mangalam2021ynet}.
Starting from $\mathbf{X}^1=\boldsymbol{\epsilon}$, the Motion Decoder takes eight Euler steps with classifier-free guidance~\cite{ho2022classifierfree} on the goal keyposes,
\begin{equation}
\mathbf{X}^{\tau-\delta}=\mathbf{X}^{\tau}-\delta\big(w\,\mathbf{v}_{\mathcal{G}}+(1-w)\,\mathbf{v}_{\varnothing}\big),
\label{eq:guide}
\end{equation}
where $\delta{=}1/8$, $\mathbf{v}_{\mathcal{G}}=\mathbf{v}_\xi(\mathbf{X}^\tau,\tau,\mathcal{M},\mathcal{G},\mathbf{q}_0,\mathbf{U})$, $\mathbf{v}_{\varnothing}$ is the same velocity with $\mathcal{G}_\varnothing$ and $w$ is the guidance weight.
The forecast is $\hat{\mathbf{X}}=\mathbf{X}^0$, and more details are in the supplementary material.

\providecommand{\MID}{\textsc{mid}}
\providecommand{\END}{\textsc{end}}
\providecommand{\sg}{\operatorname{sg}}

\section{Data Preparation}
\label{sec:dataset}
To test HArMo on seen tasks, unseen tasks and unseen datasets, we build one training set and two test sets from three public egocentric datasets with 3D hand annotations (\cref{tab:datasets}).
Our training set holds 417,288 five-second windows (580\,h) from Parts~1 to~4 of EgoDex~\cite{hoque2026egodex}, and HArMo and every ablation variant train on these same windows.
The in-domain test set is the official EgoDex test partition with 6,805 windows from 111 tasks, and 25 of these tasks never appear in training.
HOT3D~\cite{banerjee2025hot3d} and HoloAssist~\cite{wang2023holoassist} form the zero-shot test set with 9,633 windows that bring new headsets, unseen environments and new captions.
Each window holds one frame $\mathcal{I}$ with its field-of-view angles $\boldsymbol{\alpha}$, a caption $\ell$, hand steps $S^\star$, the current pose $\mathbf{q}_0$ and the ground-truth motion $\mathbf{X}^\star$ of both hands over the next 5\,s, from which we derive the ground-truth goal keyposes and interaction states.
The three datasets differ in hand labels, cameras, frame rates and text, and the next four paragraphs remove these differences in this order.

\begin{table}[t]
\centering
\footnotesize
\setlength{\tabcolsep}{3pt}
\caption{The training set and the two test sets.}
\label{tab:datasets}
\begin{tabular}{lllrr}
\toprule
Dataset & Camera & Hand labels & Frames & Windows \\
\midrule
\multicolumn{5}{l}{\textit{Training (580\,h)}} \\
EgoDex Parts 1--4 & Vision Pro & 25 joints & 62.6M & 417,288 \\
\midrule
\multicolumn{5}{l}{\textit{In-domain test (111 tasks)}} \\
EgoDex test & Vision Pro & 25 joints & 826K & 6,805 \\
\midrule
\multicolumn{5}{l}{\textit{Zero-shot test (unseen datasets)}} \\
HOT3D & Aria & MANO & 421K & 2,853 \\
HoloAssist & HoloLens 2 & 26 joints & 1.0M & 6,780 \\
\midrule
Test total & & & 2.2M & 16,438 \\
\bottomrule
\end{tabular}
\end{table}

\paragraph{Unified MANO hands.}
HOT3D annotates hands with MANO~\cite{romero2022mano}, but EgoDex and HoloAssist provide only 25 and 26 tracked joints per hand, respectively.
To train and test in one hand representation, we convert these tracked skeletons into MANO.
We keep the tracked wrist pose and fit a 15-D PCA pose of MANO with the mean shape to the 21 joints that MANO also models, skipping missing ones.
Adam~\cite{kingma2014adam} minimizes the joint reconstruction error and a temporal smoothness term for 1000 iterations at a learning rate of 0.01, as detailed in the supplementary material.
Fitted and tracked finger joints differ by 8 and 10\,mm on average on the EgoDex and HoloAssist test sets, respectively, and all metrics use the fitted joints.
HOT3D hands also take the mean shape, which gives all three datasets one MANO layer and keeps hand size out of the metrics.

\paragraph{Centered pinhole views.}
The three datasets use different cameras, and we first map every hand of the window into the camera frame of $\mathcal{I}$ with its camera pose.
Keypose lifting (\cref{eq:lift}) describes a camera only by its field-of-view angles $\boldsymbol{\alpha}$ and assumes a pinhole camera with a centered principal point.
EgoDex views already satisfy this, and we warp the HoloAssist views to such a camera.
We also undistort the fisheye Aria views of HOT3D with their own calibration to the image size and focal length of EgoDex.
HOT3D thus shares the EgoDex field of view, while HoloAssist keeps its own.
Each view's focal length and image size then determine $\boldsymbol{\alpha}$.

\paragraph{Forecast windows.}
HArMo forecasts the next 5\,s of hand motion from one frame, but episodes last from a few seconds in EgoDex to several minutes of chained actions in HoloAssist.
EgoDex stores each task demonstration as its own episode, whereas HOT3D and HoloAssist keep whole recordings.
We therefore cut every episode and recording into consecutive non-overlapping 5\,s windows, which gives all datasets one horizon.
The first frame of each window provides $\mathcal{I}$ and $\mathbf{q}_0$, and we drop windows without a valid hand pose in this frame.
Nearest-frame resampling to 10\,fps keeps every target a recorded pose and yields $T{=}50$ frames after $\mathcal{I}$.
The last window of an episode may end early, and $\mathbf{U}$ masks its missing frames and frames without a hand annotation.

\paragraph{Captions and hand steps.}
Each 5\,s window receives an action caption $\ell$ and ground-truth hand steps $S^\star$ from two VLM passes.
In the first pass, Qwen3-VL-32B~\cite{bai2025qwen3vl} views $5$ fps of the $5$\,s window with color-coded hand trajectories, writes $\ell$ and lists the hand steps in order, each with its hand, object and a verb from a closed vocabulary.
In the second pass, Gemma~4 31B~\cite{team2026gemma} verifies these labels by answering atomic yes/no questions about each step (\eg, does the right hand grasp the mug?).
Each question is answered from the video alone without the first-pass caption or hand steps, which keeps that text from priming the answers.
A rule also rejects any grasp or release step that the hand closure $b_t$ does not confirm, which keeps the hand steps consistent with the interaction states that supervise the Keypose Head.
Unlike a text-only filter, this verification checks the hand steps against both the video and the hand poses.
Every caption describes the forecast window, and all methods receive the same $\ell$ at test time.

\paragraph{Human annotation audit.}
Because $\ell$ is also a test-time input, we audit filtered annotations from all three datasets, including test windows.
Two human annotators independently reviewed $200$ windows ($100$ per EgoDex and $50$ for HOT3D and HoloAssist), checking the caption active hands and each step hand, verb, object and order.
The supplementary material reports inter-annotator Cohen's $\kappa$~\cite{cohen1960coefficient}, raw agreement and VLM accuracy against one adjudicated reference that resolves their disagreements.
Most VLM errors are left/right swaps (26\%), misclassified objects (19\%) and missed releases (19\%), mainly under heavy occlusion.

\providecommand{\MID}{\textsc{mid}}
\providecommand{\END}{\textsc{end}}
\providecommand{\sg}{\operatorname{sg}}

\section{Experiments}
\label{sec:exp}

\paragraph{Datasets and splits.}
We train on EgoDex~\cite{hoque2026egodex} Parts~1--4 and evaluate three regimes (\cref{tab:datasets}, with split details in the supplementary material).
The \emph{in-domain} held-out EgoDex test set measures forecasting accuracy with the training headset and label format.
The \emph{zero-shot cross-dataset} sets HOT3D~\cite{banerjee2025hot3d} and HoloAssist~\cite{wang2023holoassist} are excluded from training and test generalization to new capture devices, camera optics, environments and label formats.
Each ablation variant trains once on the same Parts~1--4 windows as the full model, and the in-domain test windows split into \emph{seen-task} (5559 windows, 86 tasks) and \emph{unseen-task} (1246 windows, 25 tasks) sets by whether the task occurs in Parts~1--4~\cite{jang2022bc}.

\paragraph{Training details.}
The Step Writer is RynnBrain-4B~\cite{dang2026rynnbrain}, built on Qwen3-VL-4B~\cite{bai2025qwen3vl}, and the Motion Decoder is a $\sim$550M-parameter DiT-L~\cite{peebles2023dit}, with Depth Anything~3~\cite{lin2026da3} depth and $512{\times}512$ frames.
Step Tuning trains the Step Writer for one epoch on two NVIDIA H100 (80\,GB) GPUs with frozen vision and depth encoders, while Goal-Motion Training optimizes the Keypose Head and Motion Decoder for $5$ epochs on one NVIDIA A100 (40\,GB) GPU.
Both use AdamW~\cite{kingma2014adam} in bf16 with a batch of 64 via gradient accumulation, at learning rates of $10^{-5}$ for Step Tuning and $10^{-4}$ for Goal-Motion Training (further settings in the supplement).

\paragraph{Inference protocol.}
Since future bimanual motion is multimodal, we follow standard stochastic forecasting protocols~\cite{gupta2018social,hoque2026egodex} and report the closest of $K{=}8$ parallel forecasts per window as in~\cite{wang2026empire}.
As oracle selection in best-of-$K$ can reward dispersed rather than accurate samples, we also report single forecasts ($K{=}1$).
Each HArMo forecast uses 8 Euler steps, within the 4 to 10 steps of flow-matching action models~\cite{nvidia2025gr00t,black2025pi0}.
Each baseline keeps its native sampler, all methods are scored on the same windows and frames, and zero-shot results reuse the EgoDex checkpoints without fine-tuning.

\paragraph{Baselines.}
We compare our RynnBrain-4B-based model (5.5B) with three recent VLM-conditioned hand-motion generators, MEgoHand~\cite{zhou2026megohand} (1.9B), VITRA~\cite{li2026vitra} (3.2B) and Being-H0~\cite{luo2025beingh0} at two sizes (8.2B and 15.4B).
MEgoHand and VITRA, each released in one size, are retrained on EgoDex Parts~1--4 with official code and native samplers.
They receive our frame, caption and current hand pose, plus depth or FoV where supported, and predict both hands over 50 frames in one chunk.
Both Being-H0 models, pretrained on EgoDex data that may include our test windows, run from their released checkpoints with official inference, as no training code is public, and are resampled to 50 frames (see the supplementary material).
We also compare with EMPIRE~\cite{wang2026empire} (3.2B), retrained on EgoDex Parts~1--4 with its released code and evaluated under the same protocol.

\paragraph{Evaluation metrics.}
As forecasts must place the hands where they will act and shape the fingers for the grasp, we report four complementary errors (mm) over the 21 joints of the unified MANO hands (\cref{sec:dataset}).
(i)~\textbf{MPJPE}~\cite{ionescu2014human36m} quantifies overall accuracy in the camera frame, averaging joint error over both hands and valid future frames without root alignment.
(ii)~\textbf{Final MPJPE} evaluates the last frame, exposing long-horizon drift~\cite{gupta2018social,hoque2026egodex}.
(iii)~\textbf{Wrist MPJPE} isolates global placement along the reach~\cite{zhou2026megohand}, whereas (iv)~\textbf{Finger-relative MPJPE} subtracts each wrist to capture grasp articulation alone~\cite{moon2020interhand}.
Under best-of-$K$ all metrics derive from the lowest-MPJPE sample.

\providecommand{\MID}{\textsc{mid}}
\providecommand{\END}{\textsc{end}}
\providecommand{\sg}{\operatorname{sg}}

\subsection{Main Results}
\label{sec:exp:main}

\begin{table}[t]
\centering
\footnotesize
\setlength{\tabcolsep}{3pt}
\begin{tabular}{@{}lrrrrr@{}}
\toprule
Method & Params & MPJPE$\downarrow$ & Final$\downarrow$ & Wrist$\downarrow$ & Finger-rel.$\downarrow$ \\
\midrule
MEgoHand~\cite{zhou2026megohand}   & 1.9B  & 107.71 & 105.73 & 94.90 & 57.02 \\
VITRA~\cite{li2026vitra}           & 3.2B  & 102.81 & 110.68 & 90.17 & 42.97 \\
Being-H0-8B~\cite{luo2025beingh0}  & 8.2B  & 83.79 & \underline{96.47} & 69.52 & 51.49 \\
Being-H0-14B~\cite{luo2025beingh0} & 15.4B & \underline{81.05} & 98.61 & \underline{64.81} & 50.93 \\
EMPIRE~\cite{wang2026empire}       & 3.2B  & 86.35 & 110.71 & 70.44 & \underline{42.62} \\
\midrule
\textbf{HArMo (ours)}              & 5.5B & \textbf{62.56} & \textbf{78.54} & \textbf{49.68} & \textbf{28.84} \\
\bottomrule
\end{tabular}
\caption{Best-of-8 errors (mm) on the EgoDex test set.}
\label{tab:main}
\end{table}

\begin{table}[t]
\centering
\footnotesize
\setlength{\tabcolsep}{3.5pt}
\begin{tabular}{@{}lrrrr@{}}
\toprule
 & \multicolumn{4}{c}{How far the hands move in 5\,s (mm)} \\
\cmidrule(l){2-5}
$\Delta$MPJPE$\downarrow$ & $<$50 & 50--100 & 100--150 & $\geq$150 \\
\midrule
Windows                                     & 2,511 & 2,452 & 1,142 & 700 \\
\midrule
Keypose Head (with $-$ without)             & $-$2.26 & $-$4.22 & $-$7.09 & $-$12.05 \\
Full model (HArMo $-$ Base)                 & $-$5.48 & $-$6.93 & $-$12.85 & $-$16.79 \\
HArMo $-$ Being-H0-8B~\cite{luo2025beingh0} & $-$16.29 & $-$21.30 & $-$26.25 & $-$30.54 \\
\bottomrule
\end{tabular}
\caption{Best-of-8 gaps (mm) by ground-truth hand travel.}
\label{tab:difficulty}
\end{table}

\paragraph{Accuracy against prior baselines.}
HArMo has the lowest error on all four metrics of \cref{tab:main} and lowers the MPJPE of the strongest baseline Being-H0-14B by 22.8\% with 64\% fewer parameters.
Model size alone does not close this gap, as scaling Being-H0 from 8.2B to 15.4B lowers its MPJPE by only 3.3\% and raises its Final MPJPE by 2.14\,mm, in line with the 4.6\% and 0.6\% gains that Being-H0~\cite{luo2025beingh0} and EMPIRE~\cite{wang2026empire} report for the same scaling.
HArMo instead grounds goal keyposes for each hand in the image and reads every Step Writer token through the Full-Token Memory (\cref{sec:exp:ablation}).
Moreover, HArMo lowers the MPJPE of the closest two-stage design EMPIRE by 27.6\%, and our retrained EMPIRE is within 2.2\% of the 84.53\,mm it reports under its own protocol.
Our baselines reproduce the trade-off that EMPIRE reports, with Being-H0-14B best in Wrist MPJPE and EMPIRE best in Finger-relative MPJPE, whereas HArMo lowers these best errors by 23.3\% and 32.3\%.
Notably, HArMo has a Final MPJPE at least 17.93\,mm below that of every baseline, in line with the \END{} goal keyposes.

\paragraph{Single forecast and inference cost.}
The lead of HArMo does not rest on oracle selection, as its single forecast ($K{=}1$) is at least 17.3\% below the best-of-8 MPJPE of every baseline and 37.2\% below EMPIRE at $K{=}1$ (\cref{tab:training}).
Moreover, best-of-8 selection lowers the EgoDex MPJPE of HArMo by just 6.6\% against 19.1\% for EMPIRE~\cite{wang2026empire}.
HArMo needs 0.85\,s per window on an A100 GPU, whereas it requires 23.7 and 81.9\,s for Being-H0-8B and Being-H0-14B on the same GPU.
These times are consistent with the larger size of Being-H0 and its autoregressive decoding of discrete motion tokens~\cite{luo2025beingh0}.
In contrast, HArMo generates all frames of both hands jointly by flow matching~\cite{lipman2023flow} in eight Euler steps.

\begin{figure}[t]
\centering
\includegraphics[width=\linewidth]{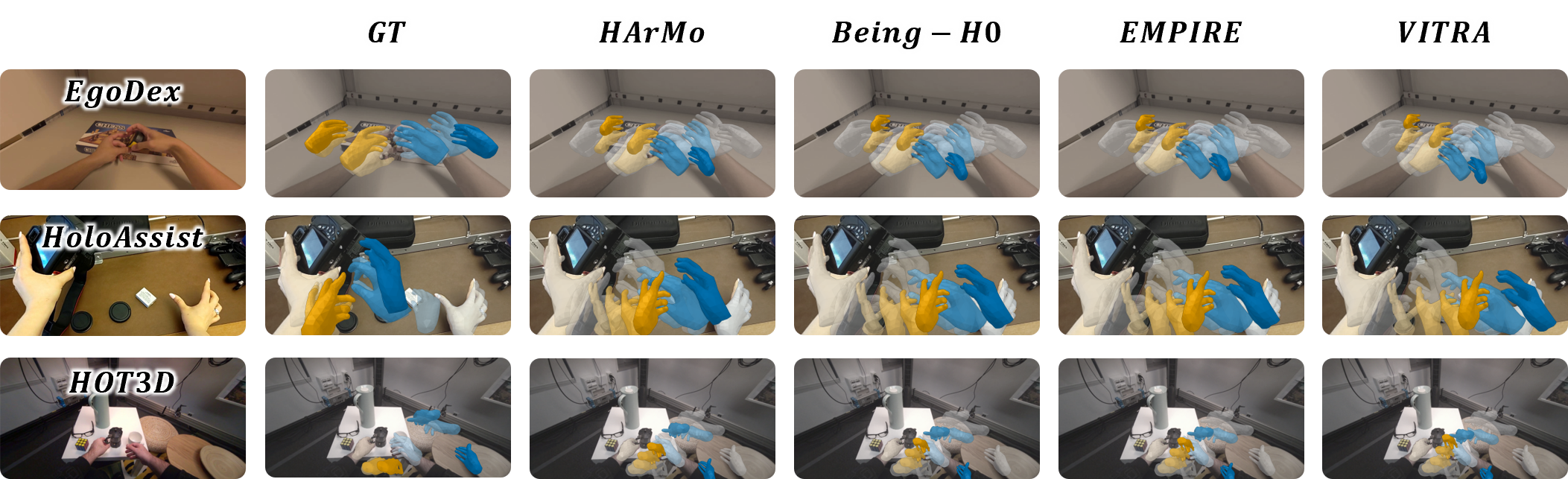}
\caption{Input frames and 5\,s ground-truth motion of both hands on EgoDex and the zero-shot HoloAssist and HOT3D.}
\label{fig:qualitative}
\end{figure}

\paragraph{Gain versus hand travel.}
\Cref{tab:difficulty} bins the EgoDex test windows by ground-truth hand travel, which no forecast affects, whereas EMPIRE bins tasks by the error of its no-plan baseline and reports a planning gain that grows from 4.6 to 49.7\,mm~\cite{wang2026empire}.
All three gaps grow with travel, as the gain of the Keypose Head rises from 2.26 to 12.05\,mm, that of the full model over Base (\cref{sec:exp:ablation}) from 5.48 to 16.79\,mm and the lead of HArMo over Being-H0-8B from 16.29 to 30.54\,mm.
We attribute this trend to the \END{} goal keyposes, which fix where each hand stops, whereas without them a small error in direction grows with the distance traveled.
Goal-conditioned forecasters support this view, as PECNet and Y-Net condition long-horizon trajectories on predicted end points and the lead of Y-Net over PECNet grows with the horizon~\cite{mangalam2020pecnet,mangalam2021ynet}.
Likewise, PerAct and RVT classify the next end-effector keyframe over voxels or image heatmaps rather than regress it~\cite{shridhar2022peract,goyal2023rvt}, much as our Keypose Head selects an image patch and interaction state for each goal keypose. \Cref{fig:qualitative} compares the 3D MANO forecasts of HArMo and the baselines with the ground truth on EgoDex, HoloAssist and HOT3D.

\subsection{Ablations}
\label{sec:exp:ablation}

\begin{table}[t]
\centering
\footnotesize
\setlength{\tabcolsep}{4pt}
\begin{tabular}{@{}llrrr@{}}
\toprule
 & & \multicolumn{1}{c}{In-domain} & \multicolumn{2}{c}{Zero-shot} \\
\cmidrule(lr){3-3}\cmidrule(l){4-5}
Model & Training & EgoDex & HOT3D & HoloAssist \\
\midrule
\multicolumn{5}{@{}l}{\textit{Best-of-8 ($K{=}8$) MPJPE$\downarrow$}} \\
Base                         & one-stage & 91.28 & 121.89 & 115.87 \\
Base                         & two-stage & \underline{72.80} & \underline{89.73} & \underline{88.54} \\
EMPIRE~\cite{wang2026empire} & two-stage & 86.35 & 114.79 & 112.06 \\
\textbf{HArMo (ours)}        & two-stage & \textbf{62.56} & \textbf{75.44} & \textbf{76.81} \\
\midrule
\multicolumn{5}{@{}l}{\textit{Single forecast ($K{=}1$) MPJPE$\downarrow$}} \\
Base                         & one-stage & 102.90 & 125.79 & 114.58 \\
Base                         & two-stage & \underline{75.02} & \underline{98.63} & \underline{91.53} \\
EMPIRE~\cite{wang2026empire} & two-stage & 106.71 & 112.83 & 110.95 \\
\textbf{HArMo (ours)}        & two-stage & \textbf{67.00} & \textbf{87.05} & \textbf{80.25} \\
\bottomrule
\end{tabular}
\caption{Training scheme and model family, MPJPE (mm).}
\label{tab:training}
\end{table}

\paragraph{Training scheme and Step Writer freezing.}
Each variant trains on EgoDex Parts~1--4 (580\,h) and is tested on the full EgoDex test set and zero-shot on HOT3D and HoloAssist, whereas EMPIRE ablates on only a 26-task subset of Part~1~\cite{wang2026empire}.
With the written plan, Base reads only the step tokens of the Step Writer, which two-stage training freezes after Step Tuning and one-stage training updates with the Motion Decoder.
This choice has the largest effect in our ablations, as one-stage training raises the MPJPE of Base in all six columns of \cref{tab:training} by more than the three components lower it in \cref{tab:ablation} (18.48 against 10.24\,mm at $K{=}8$ on EgoDex).
As a result, the one-stage Base trails EMPIRE in five of six columns, whereas the two-stage Base leads it in all six by 12.6 to 29.7\%.
Freezing lowers the in-domain MPJPE at $K{=}8$ by 20.2\%, in line with the 20.1\% that EMPIRE reports when it keeps motion gradients out of its VLM~\cite{wang2026empire} and with knowledge insulation, where gradients from a newly initialized action expert degrade the pretrained VLM~\cite{driess2025ki}.
Moreover, the same study finds that a backbone frozen straight after pretraining is not sufficient for robot control~\cite{driess2025ki}, which supports freezing the Step Writer only after Step Tuning.

\paragraph{Sources of the gain over EMPIRE.}
Before any component is added, the $K{=}8$ MPJPE of Base is already 15.7\% below EMPIRE and 10.2\% below Being-H0-14B, and even its single forecast is below the best-of-8 error of every baseline in \cref{tab:main}.
This gap mixes the changes in our Step Writer, Motion Decoder and mask input $\mathbf{U}$.
As we do not ablate the Step Writer, part of the gap may stem from the embodied egocentric training of RynnBrain-4B~\cite{dang2026rynnbrain}, which is trained particularly for egocentric observations.
On this fixed Step Writer, each component lowers MPJPE in all six columns of \cref{tab:ablation}, together by 13.2 to 15.9\% at $K{=}8$ and 10.7 to 12.3\% at $K{=}1$.
Of the 23.79\,mm gap to EMPIRE at $K{=}8$ on EgoDex, the components therefore close 43\% and Base the other 57\%.

\begin{table}[t]
\centering
\footnotesize
\setlength{\tabcolsep}{4pt}
\begin{tabular}{@{}lrrr@{}}
\toprule
 & \multicolumn{1}{c}{In-domain} & \multicolumn{2}{c}{Zero-shot} \\
\cmidrule(lr){2-2}\cmidrule(l){3-4}
MPJPE$\downarrow$ & EgoDex & HOT3D & HoloAssist \\
\midrule
\multicolumn{4}{@{}l}{\textit{Best-of-8 ($K{=}8$)}} \\
Base                          & 72.80 & 89.73 & 88.54 \\
$+$ Full-Token Memory         & 69.79 & 84.62 & 84.60 \\
$+$ 3D joint loss             & \underline{67.64} & \underline{82.89} & \underline{82.02} \\
$+$ Keypose Head (HArMo)      & \textbf{62.56} & \textbf{75.44} & \textbf{76.81} \\
Base $\rightarrow$ HArMo (\%) & $-$14.1 & $-$15.9 & $-$13.2 \\
\midrule
\multicolumn{4}{@{}l}{\textit{Single forecast ($K{=}1$)}} \\
Base                          & 75.02 & 98.63 & 91.53 \\
$+$ Full-Token Memory         & 71.51 & 94.78 & 86.49 \\
$+$ 3D joint loss             & \underline{70.86} & \underline{93.49} & \underline{83.79} \\
$+$ Keypose Head (HArMo)      & \textbf{67.00} & \textbf{87.05} & \textbf{80.25} \\
Base $\rightarrow$ HArMo (\%) & $-$10.7 & $-$11.7 & $-$12.3 \\
\bottomrule
\end{tabular}
\caption{Cumulative component ablation, MPJPE (mm).}
\label{tab:ablation}
\end{table}

\paragraph{Components and zero-shot transfer.}
The hand steps omit where the objects lie, and reading the image and depth states of the Full-Token Memory therefore lowers MPJPE by 4.1 to 4.7\% on EgoDex and by 3.9 to 5.7\% zero-shot.
Our depth tokens enter the Step Writer input, as in the depth concatenation that lowers the MPJPE of EMPIRE~\cite{wang2026empire}.
The 3D joint loss gives the smallest gain in all six columns (0.65 to 2.70\,mm), much as MDM scores slightly better without its geometric foot-contact loss~\cite{tevet2023mdm} and an auxiliary contact loss lowers the MPJPE of plain hand decoders by less than 2\% in LatentAct~\cite{prakash2025latentact}.
As each variant trains once, gaps this small may lie within run-to-run variation.
In contrast, the Keypose Head gives the largest gain in five of six columns although the Motion Decoder already reads every Step Writer token, and this gain grows with hand travel (\cref{tab:difficulty}).
It also holds zero-shot with 9.0\% on HOT3D and 6.4\% on HoloAssist against 7.5\% on EgoDex at $K{=}8$, which suggests that image-grounded goal keyposes transfer to new headsets.
Taken together, HArMo has the lowest error in all four zero-shot columns of \cref{tab:training,tab:ablation} and stays 34.3\% and 31.5\% below EMPIRE at $K{=}8$ and 22.8\% and 27.7\% at $K{=}1$ on HOT3D and HoloAssist.

\section{Conclusion}
\label{sec:conclusion}
We presented HArMo, a two-stage framework that forecasts bimanual 3D hand motion from one egocentric frame.
Using the Full-Token Memory of a frozen Step Writer, it predicts explicit image-grounded goal keyposes with interaction states and steers each hand toward them.
On EgoDex, HArMo achieves a best-of-8 MPJPE of 62.56\,mm and the lowest error on all four metrics, outperforming even the 15.4B-parameter Being-H0-14B.
Ablations further show that freezing the Step Writer matters most and that the Keypose Head's gain increases with how far the hands move.
In future work, we will forecast from past context alone and extend the goal keyposes to object and longer horizons.

{
    \small
    \bibliographystyle{ieeenat_fullname}
    \bibliography{main}
}

\clearpage
\appendix
\setcounter{figure}{0}\setcounter{table}{0}\setcounter{equation}{0}
\renewcommand{\thefigure}{S\arabic{figure}}
\renewcommand{\thetable}{S\arabic{table}}
\renewcommand{\theequation}{S\arabic{equation}}
\def\theHequation{S\arabic{equation}}\def\theHfigure{S\arabic{figure}}\def\theHtable{S\arabic{table}}
\maketitlesupplementary
\providecommand{\MID}{\textsc{mid}}
\providecommand{\END}{\textsc{end}}
\providecommand{\etal}{et al.}

\section{Implementation Details}
\label{sec:supp:impl}

This section details each part of HArMo (Sec.~3 of the main paper) in the order of the main text.
\Cref{sec:supp:impl:writer,sec:supp:impl:closure} first build the Full-Token Memory and the interaction states.
Next, \cref{sec:supp:impl:keypose,sec:supp:impl:decoder} detail the Keypose Head and the Motion Decoder.
Finally, \cref{sec:supp:impl:train,sec:supp:impl:infer} cover training and inference.

\subsection{Full-Token Memory}
\label{sec:supp:impl:writer}

\paragraph{Visual tokens.}
The Step Writer uses the RynnBrain-4B checkpoint~\cite{dang2026rynnbrain,damo2026rynnbrain4b} built on Qwen3-VL-4B-Instruct~\cite{bai2025qwen3vl}.
We first resize the frame $\mathcal{I}$ to $512{\times}512$.
The vision encoder splits the frame into 16-pixel patches and merges each $2{\times}2$ block into one of the 256 visual tokens $\mathbf{C}^{\mathcal{I}}$.
These tokens follow row-major order on the $16{\times}16$ grid.
As a result, patch $j=16r+c+1$ holds the token at the zero-based row $r$ and column $c$, and the Keypose Head reads the memory states of each patch by this index.

\paragraph{Depth and field of view.}
The frozen Depth Anything~3 (DA3-Metric-Large)~\cite{lin2026da3} reads the frame at the input size that places its patches on the same $16{\times}16$ grid as the visual tokens.
Next, a depth MLP with one hidden ReLU layer of width $2d$ maps each 1024-dimensional feature of its last backbone block to the language-model width $d{=}2560$.
The resulting 256 depth tokens $\mathbf{C}^{\mathcal{D}}$ follow the visual tokens in the same patch order and precede the caption tokens $\mathbf{C}^{\ell}$ and the FoV token $\mathbf{C}^{\alpha}$.
Each patch $j$ therefore has one RGB token and one depth token, and the Keypose Head reads both of them from the memory (Sec.~3.3).
Moreover, all views keep the principal point at the image center (Sec.~4).
The field of view $\boldsymbol{\alpha}=\big(2\arctan\tfrac{W}{2f_x},\,2\arctan\tfrac{H}{2f_y}\big)$ follows from the focal lengths and the size $W{\times}H$ of each view.
Following VITRA~\cite{li2026vitra}, a two-layer GELU MLP maps $\boldsymbol{\alpha}$ to the token $\mathbf{C}^{\alpha}$.
This token supplies the camera geometry that the square resize removes from the pixels.

\paragraph{Hand steps and memory.}
The caption $\ell$ enters an instruction template that asks for the hand steps, and the Step Writer writes $\hat S$ by greedy decoding.
After Step Tuning, it writes $\hat S$ once per training window (Sec.~3.2), and the Full-Token Memory keeps the final-layer state of every token of $[\mathbf{C};\hat S]$ (Sec.~3.3).
The Keypose Head and the Motion Decoder both read the visual, depth, caption, FoV and step tokens from this memory.

\subsection{Interaction States}
\label{sec:supp:impl:closure}

\begin{figure*}[t]
\centering
\includegraphics[width=\textwidth]{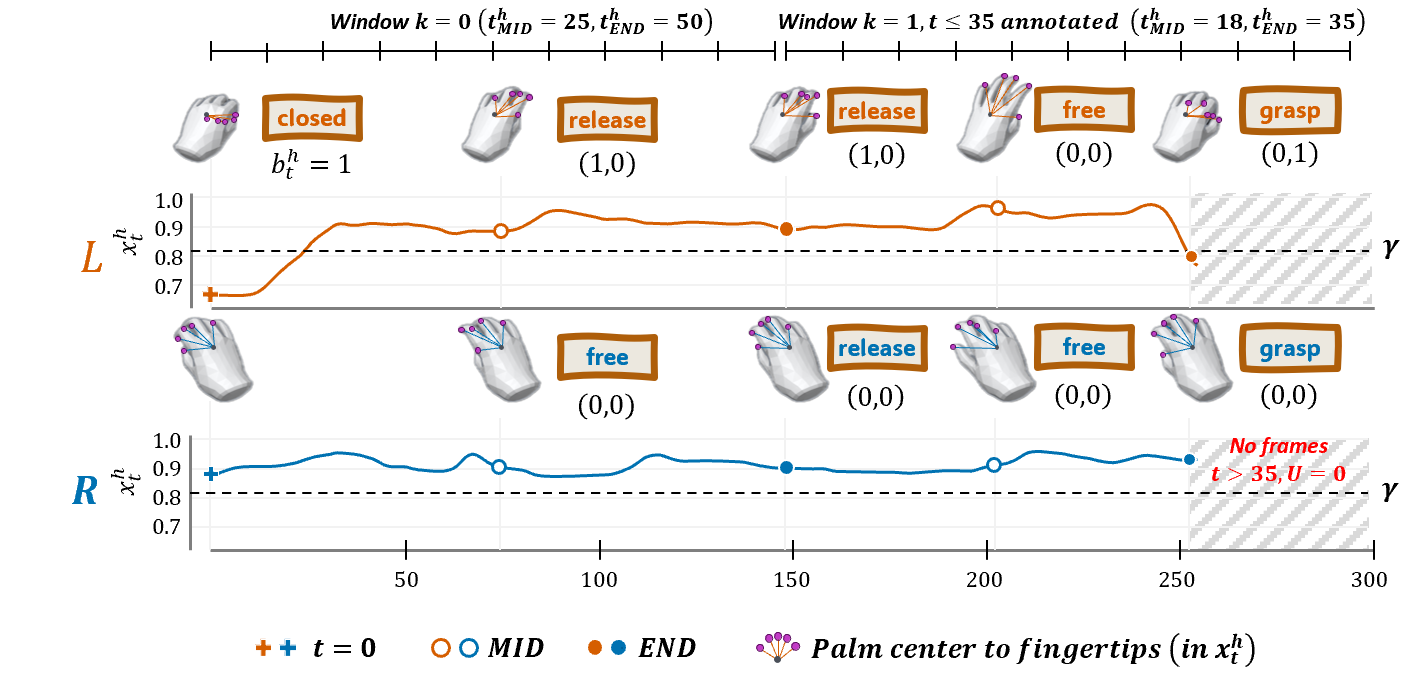}
\caption{Interaction states from hand closure on the EgoDex test episode \texttt{assemble\_disassemble\_legos/10}. Curves give the closure $\chi$ (\cref{eq:supp:impl:closure}) of both hands, the dashed line marks $\gamma$ and shaded spans mark closed frames. Markers at $t{=}0$, \MID{} and \END{} give the states of \cref{tab:supp:states}.}
\label{fig:supp:closure}
\end{figure*}

\paragraph{Closure measure.}
EgoDex provides neither contact labels nor object poses.
Therefore, we read closure from the hand pose alone.
We compute the closure of hand $h$ at frame $t$ with the mean MANO shape~\cite{romero2022mano} in the wrist frame as
\begin{equation}
\chi^h_t=\frac{\frac{1}{5}\sum_{n\in\mathcal{F}}\big\|\mathbf{J}^h_{t,n}-\bar{\mathbf{J}}^h_t\big\|_2}{\big\|\mathbf{J}^h_{t,\mathrm{mcp}}-\mathbf{J}^h_{t,\mathrm{wr}}\big\|_2},
\label{eq:supp:impl:closure}
\end{equation}
where $\mathcal{F}$ holds the five fingertips, the palm center $\bar{\mathbf{J}}^h_t$ averages the wrist and the MCP joints of the four fingers and the denominator is the wrist-to-middle-MCP length.
Since the shape is fixed, $\chi^h_t$ depends only on the finger rotations $\boldsymbol{\theta}^h_t$ and decreases as the hand closes.

\paragraph{Threshold.}
A hand counts as closed ($b^h_t{=}1$) when $\chi^h_t<\gamma$, with one threshold for both hands and all tasks.
Otsu's method~\cite{otsu1979threshold} sets $\gamma{=}0.8169$ on the closure at $t{=}0$ and at the goal frames of the unaugmented training windows, and this value stays fixed during Goal-Motion Training.
Furthermore, the closure rule of \cref{sec:supp:data:captions} uses the same flags to reject grasp and release steps that the closure does not confirm.

\paragraph{States and masking.}
The flags at $t{=}0$ and at the goal frame $t^h_m$ give the target state $\sigma^\star$ of each goal keypose (\cref{tab:supp:states,fig:supp:closure}).
Both goals of a hand compare their frame with $t{=}0$.
Consequently, a grasp made before $t^h_{\MID}$ and undone before $t^h_{\END}$ gives \textit{grasp} at \MID{} and \textit{free} at \END{}.
Since $b^h_0$ follows from $\mathbf{q}_0$, the Keypose Head masks the logits of the two states inconsistent with it in $\mathcal{L}_{\mathrm{KH}}$ and in sampling.
Therefore, its state output reduces to the closure $b^h_{t^h_m}$ (Sec.~3.3).

\paragraph{Limits of closure.}
Closure is a proxy for grasping and not for contact, and open-hand contact such as wiping or pushing counts as open.
In addition, a hand that closes without holding an object also counts as closed, since the measure reads only the hand pose.
Consequently, we use the four states only as coarse cues at the goal frames and do not evaluate them as contact predictions.

\begin{table}[t]
\centering
\footnotesize
\setlength{\tabcolsep}{3.5pt}
\begin{tabular}{@{}lccp{4.6cm}@{}}
\toprule
State & $b^h_0$ & $b^h_{t^h_m}$ & Reading \\
\midrule
\textit{free}    & 0 & 0 & stays open, as in reaching or wiping \\
\textit{grasp}   & 0 & 1 & closes, as in picking up             \\
\textit{hold}    & 1 & 1 & stays closed, as in carrying         \\
\textit{release} & 1 & 0 & opens, as in putting down            \\
\bottomrule
\end{tabular}
\caption{Interaction states of a goal keypose from the closed flags at $t{=}0$ and at the goal frame $t^h_m$. A flag of 1 marks a closed hand with $\chi^h_t<\gamma$ (\cref{eq:supp:impl:closure}). The Motion Decoder also accepts a fifth state, \textit{unknown}, which condition dropout uses (\cref{sec:supp:impl:train}).}
\label{tab:supp:states}
\end{table}

\subsection{Keypose Head}
\label{sec:supp:impl:keypose}

\paragraph{Layers.}
The two-layer transformer of Sec.~3.3 is a pre-norm decoder of width 512 with 8 heads, a feed-forward width of 2048 and no dropout.
Its four queries attend to each other and cross-attend to a linear projection of $\mathcal{M}$ and to one token that embeds $\mathbf{q}_0$ with its mask and $\tan(\boldsymbol{\alpha}/2)$.
They also cross-attend to the 256 patch keys
\begin{equation}
\mathbf{k}_j=\mathrm{LN}\big(W_{\mathcal{I}}\mathcal{M}^{\mathcal{I}}_j+W_{\mathcal{D}}\mathcal{M}^{\mathcal{D}}_j+\mathbf{e}_j\big),
\label{eq:supp:impl:key}
\end{equation}
where $\mathbf{e}_j$ is a learned embedding of patch $j$.
In Eq.~(3), linear maps of $\mathbf{o}$ and $\mathbf{k}_j$ enter the dot product with the scale $1/\sqrt{512}$.
The MLP on $[\mathbf{o},\mathbf{k}_j]$ has one GELU layer of width 256 and outputs the log depth $\log\hat z_j$ and a sub-patch point $\boldsymbol{\varphi}_j\in(0,1)^2$ after a sigmoid.
For patch $j$ at row $r_j$ and column $c_j$ (\cref{sec:supp:impl:writer}), the image point of Eq.~(4) is then
\begin{equation}
\hat{\mathbf{y}}_j=\tfrac{1}{16}\big(c_j+\varphi_{j,1},\;r_j+\varphi_{j,2}\big).
\label{eq:supp:impl:point}
\end{equation}
Finally, linear layers on $\mathbf{o}$ give the state logits and the mean $\boldsymbol{\mu}$ and log scale $\log\mathbf{s}$ of $\boldsymbol{\Sigma}=\mathrm{diag}(\mathbf{s}^2)$, with offsets in units of 0.1\,m.

\begin{figure*}[t]
\centering
\includegraphics[width=\textwidth]{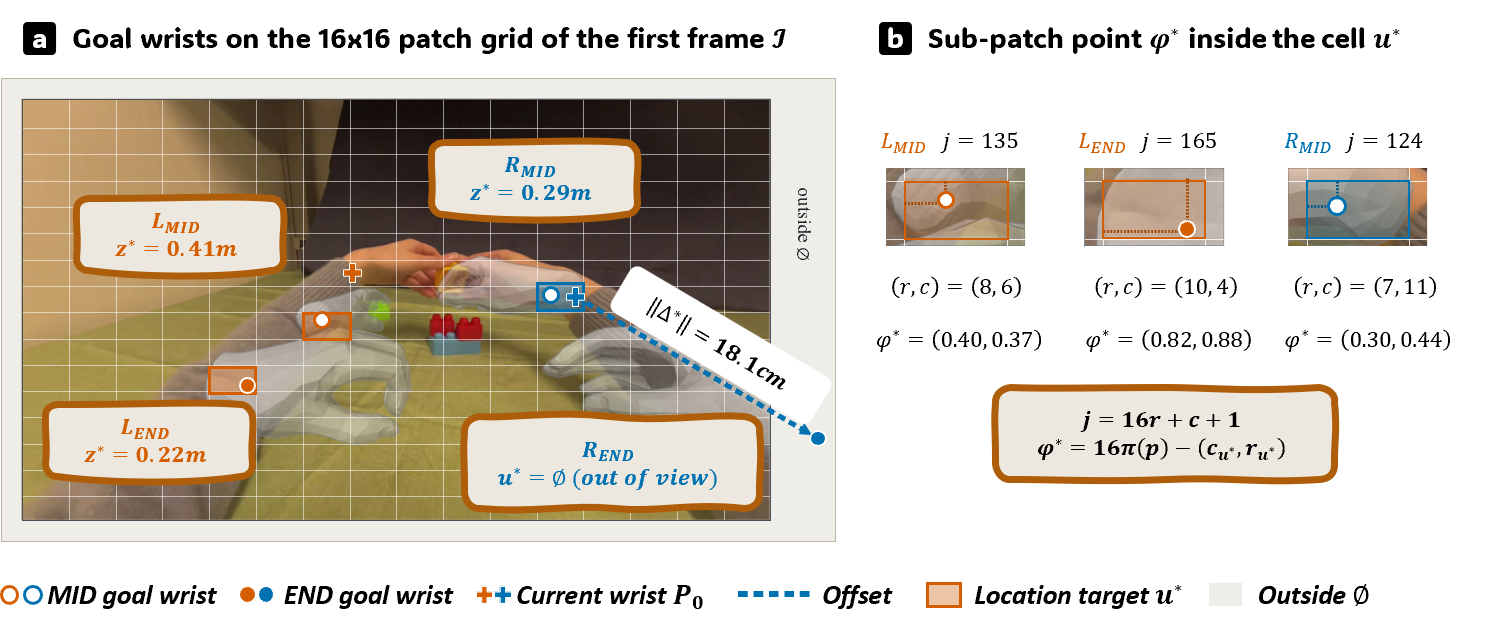}
\caption{Goal keyposes on the $16{\times}16$ patch grid of the Step Writer for the second window ($k{=}1$) of the EgoDex test episode \texttt{assemble\_disassemble\_legos/10}. Squares mark the \MID{} and \END{} targets $u^\star$, and dots mark the points $\boldsymbol{\varphi}^\star$ with depth $z^\star$ (m). The out-of-view \END{} goal takes $\varnothing$, and an arrow from $\mathbf{p}_0$ shows its offset $\boldsymbol{\Delta}^\star$. All marks are ground truth.}
\label{fig:supp:keypose}
\end{figure*}

\paragraph{Targets.}
All goals lie in the camera frame of $\mathcal{I}$ at $t{=}0$, even when the headset moves during the window (\cref{fig:supp:keypose}).
To lift a patch point at the depth $\hat z_u$, Eq.~(4) inverts the projection
\begin{equation}
\pi(\mathbf{p})=\Big(\tfrac{1}{2}+\tfrac{p_1}{2p_3\tan(\alpha_x/2)},\;\tfrac{1}{2}+\tfrac{p_2}{2p_3\tan(\alpha_y/2)}\Big)
\label{eq:supp:impl:proj}
\end{equation}
of a camera point $\mathbf{p}$ with depth $p_3$.
A goal is valid when $\mathbf{U}$ marks its frame $t^h_m$, and a valid goal wrist $\mathbf{p}=\mathbf{p}^h_{t^h_m}$ is in view when it lies more than 5\,cm in front of the camera and $\pi(\mathbf{p})\in[0,1)^2$.
Its targets are the patch $u^\star$ that contains $\pi(\mathbf{p})$, the point $\boldsymbol{\varphi}^\star=16\,\pi(\mathbf{p})-(c_{u^\star},r_{u^\star})$ and the depth $z^\star=p_3$, while every other valid goal takes $u^\star=\varnothing$.

\paragraph{Loss terms.}
$\mathcal{L}_{\mathrm{KH}}$ sums four terms with unit weights, each averaged over the goals that have its target.
The location and state cross-entropies act on the valid goals whose $\mathbf{q}_0$ is given (\cref{sec:supp:impl:train}).
Moreover, the L1 term adds the mean error of the two point coordinates to the absolute log-depth error and acts only at $u^\star$ of in-view goals, as in the offset loss of CenterNet~\cite{zhou2019objects}.
In contrast, the $\beta$-NLL~\cite{seitzer2022pitfalls} with $\beta{=}0.5$ acts on every valid goal, in view or not.
The Gaussian also covers in-view goals, for which a forecast may still draw $\varnothing$.

\subsection{Motion Decoder}
\label{sec:supp:impl:decoder}

\begin{figure}[t]
\centering
\includegraphics[width=\linewidth]{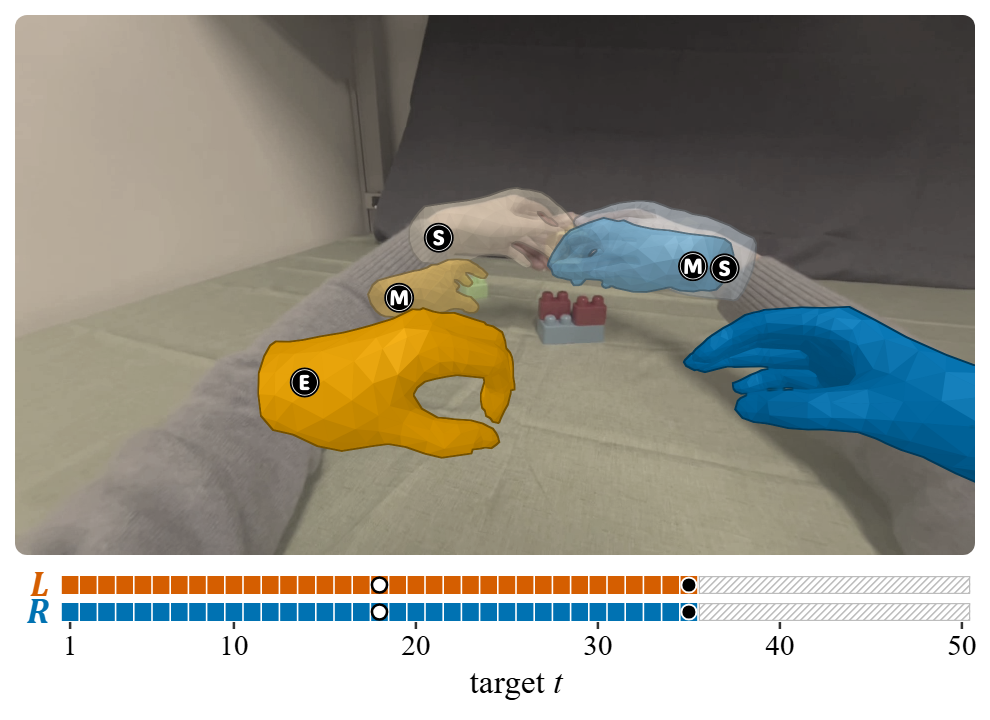}
\caption{Motion of both hands in one EgoDex test window of \texttt{assemble\_disassemble\_legos/10}, drawn as MANO hands over the input frame, with the left hand in orange and the right hand in blue. The badges S, M and E mark the wrist at $t{=}0$ and at the goal frames $t^h_{\MID}$ and $t^h_{\END}$. The bars below give the mask $\mathbf{U}$ of each hand over the targets $t$, which ends at frame 35 when the annotation stops. All values are ground truth.}
\label{fig:supp:motion}
\end{figure}

\paragraph{Motion representation.}
Each frame of $\mathbf{X}$ holds 51 values per hand in the order of Eq.~(1), namely the wrist offset (3), the rotation vector (3) and the 45 Euler angles of the 15 finger joints (\cref{fig:supp:motion}).
Together, the two hands give the 102 values of $\mathbf{x}_t$ for each of the $T{=}50$ frames.
We standardize each dimension of $\mathbf{x}_t$ and $\mathbf{q}_0$ with its mean and standard deviation over the training windows without augmentation.

\paragraph{Transformer.}
The Motion Decoder is the $\sim$550M-parameter DiT-L~\cite{peebles2023dit} of the main text, with 24 blocks of width 1024, 16 heads and an MLP ratio of 4.
Its causal self-attention normalizes queries and keys with RMSNorm~\cite{esser2024scaling}.
Each block cross-attends to the whole Full-Token Memory through a linear map from the width $d$.
Every block also carries adaLN-Zero modulation~\cite{peebles2023dit}, whose input adds a sinusoidal embedding of $\tau$ to the mean of the step-token states of $\mathcal{M}$.

\paragraph{Input tokens.}
Each motion token embeds its frame of $\mathbf{X}^\tau\odot\mathbf{U}$ together with its row of $\mathbf{U}$, and the current-pose token embeds $\mathbf{q}_0$ together with its mask.
Each goal token applies a two-layer SiLU MLP to $[\boldsymbol{\Delta},\mathrm{onehot}(\sigma),\iota,\nu]$.
Here the one-hot code includes \textit{unknown}, $\iota$ flags an in-view goal and $\nu$ a valid one.
The goal token adds a learned embedding of its hand and goal time and the learned positional embedding of the motion token at $t^h_m$.
An invalid goal zeroes its MLP input, and $\mathcal{G}_\varnothing$ marks all four goals invalid.

\paragraph{Flow time.}
In Eq.~(5), we draw $\tau\sim\mathrm{Beta}(1.5,1)$ on $[0,1]$~\cite{black2025pi0}, which favors the noisy times near $\tau{=}1$.
Furthermore, each window enters a batch as eight samples with their own $\tau$ and $\boldsymbol{\epsilon}$, and the batch of 64 counts windows.
As a result, each optimizer step trains the Motion Decoder on 512 noisy motions.

\paragraph{Motion losses.}
In Eq.~(5), $\|\cdot\|_{\mathbf{U}}$ averages the squared error over the annotated frames for the wrist (6) and finger (45) entries of each hand, and it weights these four groups by their numbers of annotated frames.
For Eq.~(6), we undo the standardization of $\hat{\mathbf{X}}^\tau$, invert Eq.~(1) with $\mathbf{q}_0$ and pass the poses through MANO with the mean shape.
MANO returns the 16 joints and 5 fingertips of our metrics in meters (Sec.~5).
Moreover, $\mathcal{L}_{\mathrm{J}}$ keeps the same weight at every flow time $\tau$.

\paragraph{Loss balance.}
Since $\mathcal{L}_{\mathrm{J}}$ is in meters and $\mathcal{L}_{\mathrm{FM}}$ in standardized units, $\lambda_{\mathrm{J}}$ balances their gradients at the decoder output,
\begin{equation}
\zeta=\frac{\|\partial\mathcal{L}_{\mathrm{J}}/\partial\hat{\mathbf{v}}\|_2}{\|\partial\mathcal{L}_{\mathrm{FM}}/\partial\hat{\mathbf{v}}\|_2},\qquad
\lambda_{\mathrm{J}}=\mathrm{clip}\big(0.3/\bar\zeta,\;1,\;10\big),
\label{eq:supp:impl:lambda}
\end{equation}
where both losses enter at unit weight and $\bar\zeta$ is the median of $\zeta$ over a short training probe.
The weighted joint gradient thus reaches about 30\% of the flow gradient within the clip, and the flow objective stays dominant.
This probe gives $\lambda_{\mathrm{J}}{=}4.14$, which stays fixed for every variant with the 3D joint loss.

\subsection{Training}
\label{sec:supp:impl:train}

\paragraph{Stages.}
Step Tuning updates the language model and the depth and FoV MLPs, while the vision encoder and Depth Anything~3 stay frozen.
Next, Goal-Motion Training freezes the whole Step Writer with its depth and FoV MLPs and trains the Keypose Head and the Motion Decoder.
Consequently, the Step Writer is insulated from the motion gradients~\cite{driess2025ki}.
Both stages use AdamW~\cite{loshchilov2019decoupled} and reach the batch of 64 through gradient accumulation.
In addition, \cref{tab:supp:hparams} lists the training settings of both stages.

\paragraph{Goal inputs.}
The Motion Decoder first trains on noised ground-truth goal keyposes and then on gradient-free samples of the Keypose Head (Sec.~3.3).
The switch happens after 2 of the 5 epochs of Goal-Motion Training.
In the first phase, each goal token holds the ground-truth state and in-view flag together with the offset $\boldsymbol{\Delta}^\star$ plus Gaussian noise.
For each goal and axis, the noise standard deviation follows the running root-mean-square error of the arg-max goals of the Keypose Head.
As a result, the noise level tracks the accuracy of the Keypose Head during training.
In the second phase, each sample receives a draw of the Keypose Head made as at inference (\cref{sec:supp:impl:infer}).
The Motion Decoder thus also learns to handle wrong states and in-view flags, which the first phase keeps correct.

\paragraph{Condition dropout.}
In both phases, 15\% of the samples receive no goal keyposes, which trains the goal-free input $\mathcal{G}_\varnothing$ (Sec.~3.3).
In addition, each goal state becomes \textit{unknown} with probability 0.15, which teaches the Motion Decoder to move without the state cue.
We also mask $\mathbf{q}_0$ in 10\% of the windows and replace every memory token by one learned null vector in 10\% of the samples.

\paragraph{Augmentation.}
Both stages apply the trajectory-aware augmentation~\cite{li2026vitra}.
Its perspective crop draws an aspect ratio log-uniformly in $[1,2]$, a field of view in $[45^\circ,150^\circ]$ no wider than the source view and an in-plane rotation of up to $30^\circ$.
It then re-centers the principal point and keeps 95\% of the bounding box of the main hand's projected trajectory in view.
Moreover, a horizontal flip with probability 0.5 mirrors the view and the motion of both hands with their wrist and finger rotations.
The flip also swaps the two hands and the words left and right in the caption and the hand steps.
Finally, color jitter changes the image colors, and test frames stay unaugmented.

\begin{table}[t]
\centering
\footnotesize
\providecommand{\cellstack}[1]{\begin{tabular}[c]{@{}c@{}}#1\end{tabular}}
\setlength{\tabcolsep}{5pt}
\renewcommand{\arraystretch}{1.2}
\begin{tabular}{@{}lcc@{}}
\toprule
 & Stage~1 & Stage~2 \\
 & {\scriptsize Step Tuning} & {\scriptsize Goal-Motion Training} \\
\midrule
Trained & \cellstack{language model,\\ depth and FoV MLPs} & \cellstack{Keypose Head,\\ Motion Decoder} \\
Frozen & \cellstack{vision encoder,\\ Depth Anything~3} & \cellstack{Step Writer with its MLPs,\\ Depth Anything~3} \\
Objective & $\mathcal{L}_{\mathrm{step}}$ & $\mathcal{L}_{\mathrm{FM}}+\lambda_{\mathrm{J}}\mathcal{L}_{\mathrm{J}}+\mathcal{L}_{\mathrm{KH}}$ \\
\midrule
Epochs & 1 & 5 \\
Learning rate & $10^{-5}$ & $10^{-4}$ \\
Batch size & \multicolumn{2}{c}{64} \\
Optimizer & \multicolumn{2}{c}{AdamW $(0.9, 0.999)$, weight decay 0.1} \\
Schedule & \multicolumn{2}{c}{constant, no warm-up, gradient clipping at 1.0} \\
\midrule
GPUs & 2$\times$ H100 (80\,GB) & 1$\times$ A100 (40\,GB) \\
\bottomrule
\end{tabular}
\caption{Training settings of the two stages on the EgoDex Parts~1--4 windows (\cref{sec:supp:data:splits}). Step Tuning trains the Step Writer, and Goal-Motion Training trains the Keypose Head and the Motion Decoder on its frozen memory. The text of \cref{sec:supp:impl:train} gives the remaining settings of Goal-Motion Training.}
\label{tab:supp:hparams}
\end{table}

\subsection{Inference}
\label{sec:supp:impl:infer}

\paragraph{Goal draws.}
At test time, the Step Writer and the Keypose Head run once per window.
Each forecast draws the location of every goal keypose from the 257 classes of Eq.~(3).
A window needs the pose of at least one hand at $t{=}0$ (Sec.~4), and a hand without it has no valid goal (\cref{sec:supp:data:windows}).
For each valid goal, a drawn patch gives $\hat{\boldsymbol{\Delta}}$ by Eq.~(4), while a drawn $\varnothing$ or a masked $\mathbf{q}_0$ gives $\hat{\boldsymbol{\Delta}}\sim\mathcal{N}(\boldsymbol{\mu},\boldsymbol{\Sigma})$.

\paragraph{Euler steps and guidance.}
From $\mathbf{X}^1=\boldsymbol{\epsilon}$, the Motion Decoder applies Eq.~(7) in eight Euler steps of size $\delta{=}1/8$.
With $w{=}1$, Eq.~(7) reduces to the goal-conditioned velocity $\mathbf{v}_{\mathcal{G}}$, and a larger $w$ strengthens the goal condition.
We use $w{=}2$ for both best-of-8 and the single forecast ($K{=}1$).
Furthermore, the single forecast comes from a separate run that draws one forecast per window, independently of the eight forecasts of best-of-8.

\providecommand{\END}{\textsc{end}}

\section{Dataset and Annotation}
\label{sec:supp:data}

\begin{figure*}[t]
\centering
\includegraphics[width=\textwidth]{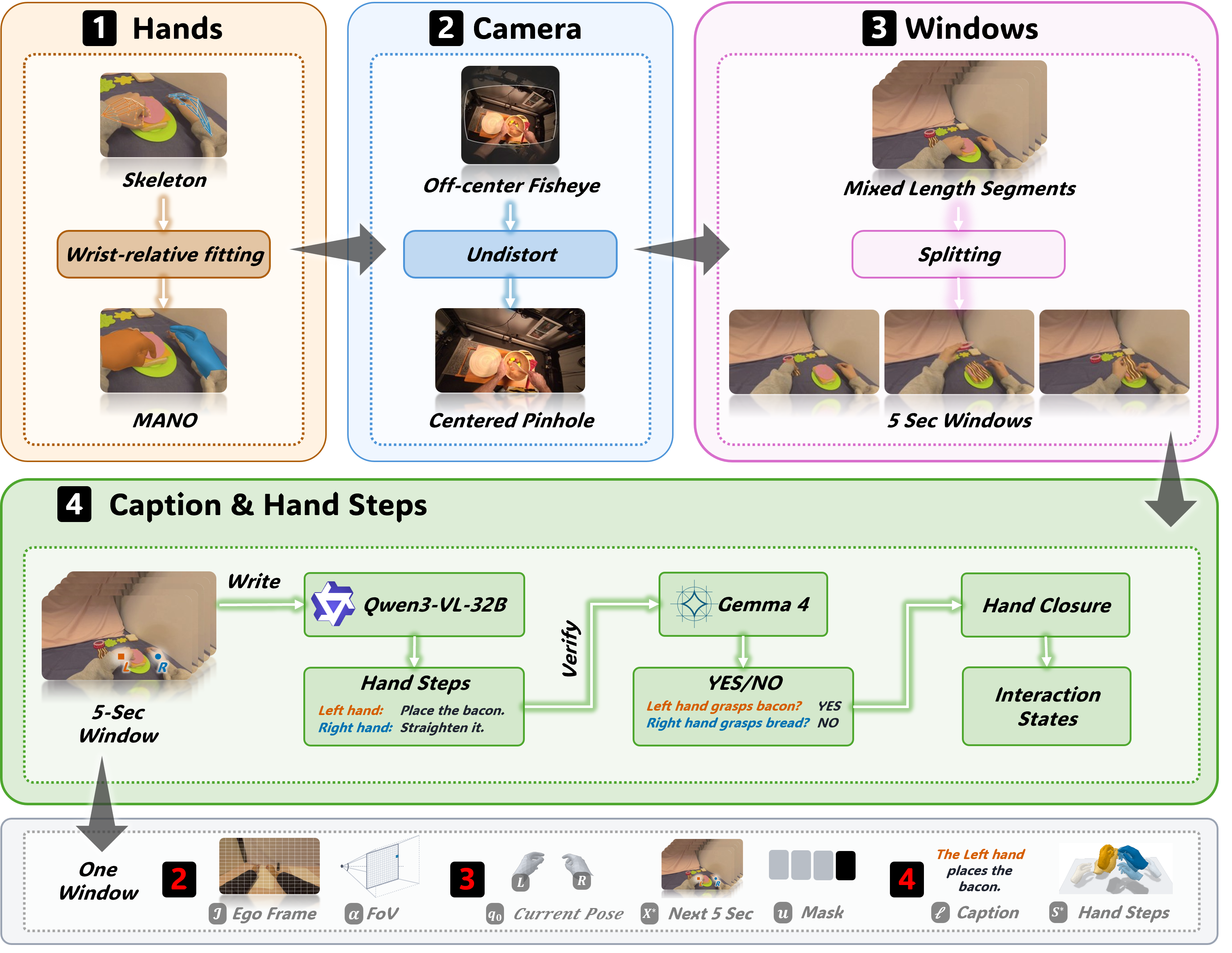}
\caption{Data preparation of each recording. (1) The tracked hand skeleton of every frame receives a MANO fit in the frame of the tracked wrist (\cref{sec:supp:data:mano}). (2) Every view becomes a pinhole camera with a centered principal point (\cref{sec:supp:data:views}). (3) Each recording splits into 5\,s forecast windows (\cref{sec:supp:data:windows}). (4) Qwen3-VL-32B writes the caption and the hand steps of each window, Gemma~4 31B verifies them with yes/no questions and the hand closure checks their grasp and release steps against the interaction states (\cref{sec:supp:data:captions}). The bottom row lists the contents of one window, and its red numbers give the step that produces each item. These items are the frame $\mathcal{I}$, the field of view $\boldsymbol{\alpha}$, the current pose $\mathbf{q}_0$, the next 5\,s of motion $\mathbf{X}^\star$, the mask $\mathbf{U}$, the caption $\ell$ and the hand steps $S^\star$.}
\label{fig:supp:pipeline}
\end{figure*}

This section details the data preparation of Sec.~4 of the main paper in the order of the main text.
\Cref{sec:supp:data:splits} first lists the training and test sets with their seen and unseen tasks.
Next, \cref{sec:supp:data:mano,sec:supp:data:views,sec:supp:data:windows} cover the MANO fit, the camera views and the forecast windows with the mask $\mathbf{U}$.
Finally, \cref{sec:supp:data:captions,sec:supp:data:audit} describe the captions and hand steps and their human audit.
In addition, \cref{fig:supp:pipeline} summarizes the four steps that turn each recording into annotated forecast windows.

\subsection{Training and Test Sets}
\label{sec:supp:data:splits}

\paragraph{EgoDex.}
EgoDex~\cite{hoque2026egodex} releases its training data in parts with disjoint tasks and holds out one official test partition.
We train on Parts~1--4, which hold 86 tasks and the 580\,h of training windows in Tab.~1 of the main paper.
In contrast, the official test partition covers 111 tasks in 3,243 episodes and 7.65\,h of recordings.
Consequently, the 86 training tasks form the seen-task split, and the other 25 test tasks form the unseen-task split.

\paragraph{Zero-shot datasets.}
From HOT3D~\cite{banerjee2025hot3d}, we use all 136 Aria recordings with public ground-truth hand annotations, which come from 9 participants.
The other 62 Aria recordings belong to the HOT3D test split, whose ground-truth poses are accessible only through the benchmark evaluation servers~\cite{banerjee2025hot3d}.
We therefore cannot score forecasts on these recordings and leave them unused.
In addition, we use 134 HoloAssist~\cite{wang2023holoassist} recordings from its official test split, each with hand and camera poses.
HArMo never trains on either dataset, and Tab.~1 of the main paper lists their windows, cameras and hand labels.

\subsection{MANO Fit}
\label{sec:supp:data:mano}

\begin{figure*}[t]
\centering
\includegraphics[width=\textwidth]{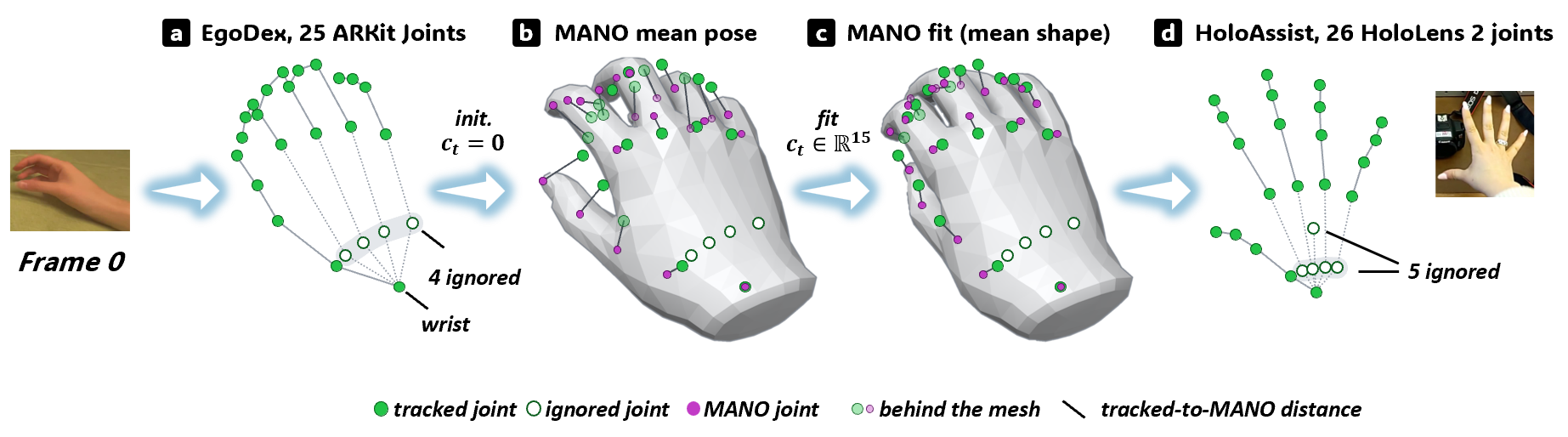}
\caption{MANO fit of the right hand in frame 0 of the EgoDex test episode \texttt{assemble\_disassemble\_legos/10}. Panel (a) shows the 25 tracked ARKit joints, and hollow dots mark the four metacarpals that the fit ignores. Panel (b) shows MANO in its mean pose at the tracked wrist, which initializes the fit, and panel (c) shows the fitted hand with the mean shape. Green dots mark the tracked joints and purple dots the MANO joints, and thin lines join each tracked joint to its MANO joint. Panel (d) shows the 26 HoloLens~2 joints of a HoloAssist hand, where hollow dots mark the five palm joints that the fit ignores.}
\label{fig:supp:mano}
\end{figure*}

\paragraph{Joint map.}
EgoDex tracks 25 joints per hand with ARKit, and HoloAssist tracks 26 with the HoloLens~2.
Both skeletons contain the 21 joints of MANO~\cite{romero2022mano}, namely the wrist and four joints along each finger up to its tip.
The fit therefore ignores the remaining four joints of EgoDex and five of HoloAssist, which all lie in the palm (\cref{fig:supp:mano}).

\paragraph{Wrist alignment.}
The fit keeps the tracked wrist, whose position gives $\mathbf{p}^h_t$ and whose rotation times a constant rotation $\mathbf{R}^h_{\mathrm{al}}$ gives $\mathbf{R}^h_t$.
Here $\mathbf{R}^h_{\mathrm{al}}$ turns the tracked wrist axes into the MANO wrist axes.
We estimate $\mathbf{R}^h_{\mathrm{al}}$ once per hand as the least-squares rotation~\cite{kabsch1976solution} between the four wrist-to-knuckle vectors of the MANO mean pose and the tracked ones.
Moreover, for the left hand, we turn the MANO joints by $180^\circ$ about the wrist $x$ axis with $\mathrm{diag}(1,-1,-1)$, which matches the axes of the left ARKit wrist~\cite{wang2026empire}.

\paragraph{Pose fit.}
For each hand and episode, the fit optimizes the 15 PCA pose coefficients $\mathbf{c}_t$ of all $N$ frames together.
MANO takes the mean shape and adds its mean pose to the PCA pose.
Consequently, $\mathbf{c}_t{=}\mathbf{0}$ gives the mean pose, which initializes the fit.
With both joint sets in the frame of the tracked wrist, the fit then minimizes
\begin{equation}
\begin{aligned}
E={}&\frac{100}{20N}\sum_{t=1}^{N}\sum_{n=1}^{20}\big\|\mathbf{J}_{t,n}(\mathbf{c}_t)-\tilde{\mathbf{J}}_{t,n}\big\|_2^2\\
&+\frac{0.2}{N-1}\sum_{t=1}^{N-1}\big\|\mathbf{c}_{t+1}-\mathbf{c}_t\big\|_2^2,
\end{aligned}
\end{equation}
where $\mathbf{J}_{t,n}$ and $\tilde{\mathbf{J}}_{t,n}$ are the fitted and tracked finger joints $n$ of frame $t$ in meters.
Adam~\cite{kingma2014adam} minimizes $E$ with these weights at a learning rate of 0.01~\cite{wang2026empire}.
The fitted joints then replace the tracked ones in every loss and metric.

\paragraph{Fit error.}
We measure the fit by the distance between fitted and tracked finger joints, averaged over the 20 finger joints and the frames of each episode and then over the episodes.
The wrist matches by construction, and Sec.~4 of the main paper reports this error on the EgoDex and HoloAssist test sets.
Furthermore, \cref{fig:supp:mano} shows the fit on one EgoDex frame, from the tracked joints through the mean-pose initialization to the fitted hand.

\paragraph{HOT3D.}
Since HOT3D gives MANO poses directly, we keep its wrists and PCA poses and only replace the shape of each participant by the mean shape.
This replacement moves the HOT3D joints by 3.5\,mm on average. %
As a result, all three datasets share one MANO layer, which keeps hand size out of the metrics (Sec.~4).

\subsection{Camera Alignment}
\label{sec:supp:data:views}

The three datasets use different cameras, and we first map every hand into one camera frame.
For every frame of a window, both hands move from world coordinates into the camera of its first frame $\mathcal{I}$ with the inverse camera pose at $t{=}0$.
As a result, the motion and the goal keyposes stay in this camera frame even when the headset moves during the window (\cref{fig:supp:keypose}).
However, the lifting of Eq.~(4) describes a camera only by its field-of-view angles and assumes a centered principal point (Sec.~4).
The following paragraphs therefore bring each dataset to such a camera.

\paragraph{EgoDex.}
Every EgoDex video uses the same pinhole camera with $1920{\times}1080$ pixels and $f_x{=}f_y{=}736.63$\,px.
Its principal point already lies at the image center, and EgoDex views need no warp (Sec.~4).
Moreover, the field-of-view formula of \cref{sec:supp:impl:writer} gives $\boldsymbol{\alpha}{=}(105.0^\circ,72.5^\circ)$.

\paragraph{HOT3D.}
The Aria RGB camera of HOT3D has a fisheye lens.
For each window, we therefore render a virtual pinhole view from the same camera center with the EgoDex image size, focal length and centered principal point.
Since hands sit low in the Aria view, this virtual camera also tilts $10^\circ$ downward about its $x$ axis, and the hand poses follow the same rotation into it.
Each pixel of this view casts a pinhole ray, and the online-calibrated Fisheye624 model of the recording~\cite{banerjee2025hot3d} projects the ray into the Aria image to sample its color.
Pixels whose rays lie more than $60^\circ$ from the Aria optical axis stay black, which affects 0.34\% of the pixels.
As a result, HOT3D shares the EgoDex angles $\boldsymbol{\alpha}$, which Sec.~4 of the main paper also states.

\paragraph{HoloAssist.}
The HoloLens~2 RGB camera of HoloAssist has its principal point left of and above the image center, by up to about 10 and 20 pixels.
We therefore warp each frame to a centered principal point by
\begin{equation}
\mathbf{a}'=\mathbf{K}_{\mathrm{c}}\mathbf{K}^{-1}\mathbf{a},\qquad
\mathbf{K}_{\mathrm{c}}=\begin{pmatrix}f_x&0&W/2\\0&f_y&H/2\\0&0&1\end{pmatrix},
\end{equation}
where $\mathbf{a}$ is a pixel in homogeneous coordinates and $\mathbf{K}$ holds the calibrated focal lengths $f_x,f_y$ and the principal point of the recording.
Since $\mathbf{K}_{\mathrm{c}}$ keeps both focal lengths, the warp only shifts the image and keeps the camera center, axes and image size.
As a result, the hand poses stay unchanged, and HoloAssist keeps its own field of view (Sec.~4).
Moreover, the hand and camera poses come from the synchronized HoloAssist files, which align one pose with each video frame.

\subsection{Forecast Windows}
\label{sec:supp:data:windows}

\paragraph{Window grid.}
EgoDex and HOT3D record at 30\,fps.
Window $k$ of such an episode or recording with $N$ frames starts at frame $150k$ for $k<\lceil N/150\rceil$, and its first frame gives $\mathcal{I}$ and $\mathbf{q}_0$.
At 30\,fps, nearest-frame resampling to 10\,fps takes every third frame, and target $t\in\{1,\dots,T\}$ is frame $150k+3t$.

\paragraph{Annotated frames.}
On EgoDex, a hand is annotated in a frame when its wrist pose and the 21 tracked joints that the fit uses are finite.
On HOT3D, the MANO pose of the hand must exist and pass the quality check of HOT3D.
On HoloAssist, the HoloLens~2 tracker must mark the hand as active and the 21 joints that the fit uses as valid.
The mask $\mathbf{U}\in\{0,1\}^{T\times2}$ sets $U^h_t{=}1$ when target $t$ lies inside the episode and hand $h$ is annotated both there and at $t{=}0$, since Eq.~(1) measures the motion from $\mathbf{q}_0$.
In particular, every EgoDex test frame is annotated, and $\mathbf{U}$ there masks only targets past the episode end, which occur only in the last window of an episode.

\paragraph{Kept windows.}
We keep a window when at least one hand is annotated at $t{=}0$ (Sec.~4) and $\mathbf{U}$ marks at least one of its targets, which $t^h_{\END}$ needs (Sec.~3.3).
Tab.~1 of the main paper gives the resulting window counts.
Furthermore, \cref{fig:supp:motion} shows $\mathbf{U}$ for one EgoDex test window that ends early.

\subsection{Captions and Hand Steps}
\label{sec:supp:data:captions}

\begin{figure*}[t]
\centering
\begingroup
\scriptsize
\setlength{\tabcolsep}{5pt}
\renewcommand{\arraystretch}{1.25}
\begin{tabular}{|p{\dimexpr0.5\textwidth-2\tabcolsep-1.5\arrayrulewidth\relax}|p{\dimexpr0.5\textwidth-2\tabcolsep-1.5\arrayrulewidth\relax}|}
\hline
\footnotesize\textbf{First pass (Qwen3-VL-32B).} & \footnotesize\textbf{Second pass (Gemma~4 31B).}\tabularnewline
\hline
\ttfamily\raggedright\
You see 25 frames (5 fps) of one 5-second egocentric video, labeled Frame 1 to Frame 25 in temporal order. The wrist path of each hand over the whole video is drawn on every frame, orange with the letter L for the left hand and blue with the letter R for the right hand. Left and right always mean the camera wearer's own hands and not the sides of the image. Do not confuse the two hands when they cross or occlude each other.\par\smallskip
Task 1. Write one short caption that names each active hand and its main action, e.g. "The left hand places the bacon on the bread."\par\smallskip
Task 2. List the hand steps in temporal order. Each step is one sub-action and has three fields.\par
- hand: left, right or both.\par
- verb: exactly one verb from VERBS, the closest one if none fits exactly.\par
- object: the object that the hand acts on, with its color only if needed to tell it apart.\par\smallskip
Rules.\par
- Describe only what the frames show, and do not guess from the task or the scene.\par
- Use grasp when a hand closes on an object and release when it opens and lets go of it.\par
- Write no step for an idle hand, and write at most 6 steps.\par
- The drawn paths are not objects. Never name them or take their colors.\par\smallskip
VERBS = reach, grasp, hold, release, place, lift, lower, push, pull, slide, rotate, flip, open, close, insert, remove, press, screw, unscrew, pour, scoop, wipe, fold, unfold, stack, align, straighten, tie, squeeze, shake, roll, throw, catch, type, write, hand over.\par\smallskip
Return only this JSON.\par
\{"caption": "...", "steps": [\{"hand": "...", "verb": "...", "object": "..."\}, ...]\} &
\ttfamily\raggedright\
You see one 5-second egocentric video, labeled Frame 1 to Frame 25 in temporal order. Left and right always mean the camera wearer's own hands and not the sides of the image. Answer the question from these frames alone. Answer yes only when the frames clearly show what the question states, and answer no otherwise.\par\smallskip
Question. \{question\}\par
Answer with one word, yes or no.\par\medskip
Question templates for one hand step.\par
- Action. Does the \{hand\} hand \{verb\} the \{object\}?\par
- Object. Is there a \{object\} in the video?\par
- Order, from the second step on. Does the \{hand\} hand \{verb\} the \{object\} after \{previous step\}?\par\smallskip
Example. The step "right hand, grasp, mug" gives "Does the right hand grasp the mug?" and "Is there a mug in the video?".\tabularnewline
\hline
\end{tabular}
\endgroup
\caption{Condensed prompts of the two VLM passes. In the first pass, Qwen3-VL-32B writes the caption and the ordered hand steps, each with its hand, object and verb. In the second pass, Gemma~4~31B answers the yes/no questions of each hand step from the video alone. In the second box, braces mark the fields that each hand step fills in, and the templates at its bottom turn one hand step into its questions.}
\label{fig:supp:prompts}
\end{figure*}

\paragraph{First pass.}
Qwen3-VL-32B~\cite{bai2025qwen3vl} views the forecast window at 5\,fps with color-coded hand trajectories projected onto the frames~\cite{li2026vitra}.
The first prompt of \cref{fig:supp:prompts} then asks for the caption $\ell$ and the ordered hand steps, each with its hand, object and verb.
 Each hand step thus describes one sub-action of the left, the right or both hands.

\paragraph{Second pass.}
Next, templates turn each hand step into atomic yes/no questions about its action, object and order, and one of them asks whether the right hand grasps the mug. 
Gemma~4 31B~\cite{team2026gemma} answers each question from the video of the window alone, without the first-pass caption or hand steps~\cite{dhuliawala2024cove}.
A hand step with a \emph{no} answer is removed, and the remaining hand steps keep their order. 
In addition, the closure flags $b^h_t$ of \cref{sec:supp:impl:closure} check every grasp and release step, which keeps the hand steps consistent with the interaction states.
Therefore, a grasp step  needs its hand to close within the window, while a release step needs it to open, and the rule rejects every other grasp or release step.

\subsection{Human Audit}
\label{sec:supp:data:audit}

\paragraph{Sampling and review.}
We select 200 windows at random, 100 from EgoDex and 50 each from HOT3D and HoloAssist, and 140 of them are test windows.
Two annotators then review each window independently.
They check which hands the caption names as active, together with the hand, verb and object of each hand step and the order of the hand steps.
Finally, a third annotator of the team resolves their disagreements into one adjudicated reference.
\Cref{tab:supp:audit} reports Cohen's $\kappa$~\cite{cohen1960coefficient} and the raw agreement between the two annotators, together with the VLM accuracy against the adjudicated reference.

\begin{table}[t]
\centering
\footnotesize
\setlength{\tabcolsep}{4pt}
\begin{tabular}{@{}lccc@{}}
\toprule
Field & $\kappa$ & Agreement (\%) & VLM accuracy (\%) \\
\midrule
Caption active hands & 0.85 & 97.2 & 95.8 \\
Step hand            & 0.90 & 96.2 & 90.3 \\
Step verb            & 0.88 & 93.8 & 92.4 \\
Step object          & 0.91 & 97.3 & 94.5 \\
Step order           & 0.83 & 89.9 & 91.8 \\
All fields           & 0.87 & 94.9 & 93.0 \\
\bottomrule
\end{tabular}
\caption{Human audit of the filtered annotations on 200 windows. Cohen's $\kappa$ and the raw agreement compare the two annotators, and the VLM accuracy compares the VLM labels with the adjudicated reference. The last row averages the five fields.}
\label{tab:supp:audit}
\end{table}

\providecommand{\END}{\textsc{end}}

\section{Baselines and Evaluation Protocol}
\label{sec:supp:base}

This section details the baselines and the evaluation protocol of Sec.~5 of the main paper.
\Cref{sec:supp:base:models} first describes how each baseline receives our inputs and forecasts our targets, which extends the Baselines paragraph of Sec.~5.
Next, \cref{sec:supp:base:eval} covers the test windows, the four metrics, the two readouts, the hand-travel bins and the inference time.

\subsection{Baselines}
\label{sec:supp:base:models}

\paragraph{Shared setup.}
Every method receives the same test frame $\mathcal{I}$ and caption $\ell$, and its forecast of both hands is scored on the $T{=}50$ targets of the window, which span 5\,s at 10\,fps.
All forecasts lie in the camera frame of $\mathcal{I}$ (\cref{sec:supp:data:views}), and the metrics compare them on the 21 joints of the unified MANO hands (Sec.~4).
The retrained baselines run their official code on EgoDex Parts~1--4 (\cref{sec:supp:data:splits}), and no test window enters their training.
Moreover, the wrist motion and finger rotations of every forecast pass through the mean-shape MANO layer of the ground truth, which gives its 21 joints (\cref{sec:supp:data:mano}).

\paragraph{MEgoHand.}
MEgoHand~\cite{zhou2026megohand} natively forecasts only the right hand in chunks of 16 frames.
We extend its state and action vectors to both hands, and one chunk thus forecasts the two hands together.
It receives our frame, caption and current pose of both hands, together with monocular depth~\cite{zhou2026megohand}.
Its retrained model then forecasts all 50 targets of both hands in one chunk (Sec.~5).
Its forecasts keep the native flow-matching sampler of MEgoHand~\cite{zhou2026megohand}.

\paragraph{VITRA.}
VITRA~\cite{li2026vitra} natively forecasts both hands in chunks of 16 frames.
It receives our frame, caption, current pose of both hands and field of view $\boldsymbol{\alpha}$ (\cref{sec:supp:impl:writer}), and it takes no depth input.
Its retrained model instead forecasts all 50 targets in one chunk, with neither a rollout of chunks nor any resampling.
Moreover, its forecasts keep the denoising steps and the classifier-free guidance scale of its paper~\cite{li2026vitra,ho2022classifierfree}.

\paragraph{Being-H0.}
Both Being-H0 models~\cite{luo2025beingh0} run from their released checkpoints with official inference, since no training code is public (Sec.~5).
Being-H0 reserves only 5\% of its videos for evaluation~\cite{luo2025beingh0}, and its EgoDex pretraining data may therefore include our test windows.
Moreover, we adapt both models to our protocol.
Their input is the current EgoDex frame, warped from its camera intrinsics to the canonical camera space of Being-H0, together with the same caption $\ell$.
Since Being-H0 takes no current hand pose, no pose initialization is provided.
Its fixed block length and block count give 5\,s of motion, which is 75 frames at 15\,fps.
Finally, its motion tokenizer decodes these frames to MANO hands in the camera frame, and we resample them linearly in time to our 50 targets at 10\,fps.

\paragraph{EMPIRE.}
EMPIRE~\cite{wang2026empire} is retrained on EgoDex Parts~1--4 with its released code and evaluated under the same protocol as HArMo (Sec.~5).
Its training keeps the two stages of this code, which first tune its VLM to write a plan for each hand and then train a flow-matching DiT on the frozen VLM~\cite{wang2026empire}.
At test time, EMPIRE receives our frame, caption, current pose of both hands and field of view, together with its own Depth Anything~3 depth~\cite{lin2026da3}.
In addition, its forecasts keep the native flow-matching sampler of EMPIRE~\cite{wang2026empire}.

\subsection{Evaluation Protocol}
\label{sec:supp:base:eval}

\paragraph{Test windows.}
On each test set of Tab.~1 of the main paper, all reported methods forecast the same windows, and every metric scores only the targets that $\mathbf{U}$ marks (\cref{sec:supp:data:windows}).
Furthermore, zero-shot results reuse the EgoDex checkpoints without fine-tuning, and the HOT3D and HoloAssist views follow \cref{sec:supp:data:views}.
As a result, every comparison rests on the same test windows and the same ground-truth targets.

\paragraph{Metrics.}
All four metrics of Sec.~5 compare the forecast joints $\hat{\mathbf{J}}^h_{t,n}$ with the fitted ground-truth joints $\mathbf{J}^h_{t,n}$ of hand $h$ at target $t$ in millimeters.
Both joint sets lie in the camera frame of $\mathcal{I}$ without root alignment, and joint $n{=}0$ is the wrist.
For each window, the errors at one target and their pooling over the window are
\begin{equation}
\begin{aligned}
e^h_t&=\tfrac{1}{21}\textstyle\sum_{n=0}^{20}\big\|\hat{\mathbf{J}}^h_{t,n}-\mathbf{J}^h_{t,n}\big\|_2,\quad
e^h_{t,\mathrm{wr}}=\big\|\hat{\mathbf{J}}^h_{t,0}-\mathbf{J}^h_{t,0}\big\|_2,\\
e^h_{t,\mathrm{fr}}&=\tfrac{1}{20}\textstyle\sum_{n=1}^{20}\big\|(\hat{\mathbf{J}}^h_{t,n}-\hat{\mathbf{J}}^h_{t,0})-(\mathbf{J}^h_{t,n}-\mathbf{J}^h_{t,0})\big\|_2,\\
\mathrm{P}[e]&=\frac{\sum_{h}\sum_{t=1}^{T}U^h_t\,e^h_t}{\sum_{h}\sum_{t=1}^{T}U^h_t},\quad
e_{\mathrm{fin}}=\tfrac{1}{|\mathcal{H}|}\textstyle\sum_{h\in\mathcal{H}}\,e^h_{t^h_{\END}},
\end{aligned}
\label{eq:supp:base:metrics}
\end{equation}
where $\mathcal{H}$ holds the hands with at least one marked target and $t^h_{\END}$ is the last target that $\mathbf{U}$ marks for hand $h$ (Sec.~3.3).
Within a window, MPJPE, Wrist MPJPE and Finger-relative MPJPE are $\mathrm{P}[e]$, $\mathrm{P}[e_{\mathrm{wr}}]$ and $\mathrm{P}[e_{\mathrm{fr}}]$, which pool both hands, while Final MPJPE is $e_{\mathrm{fin}}$.
Each reported value then averages the test windows with equal weight.

\paragraph{Readouts.}
Each method draws eight parallel forecasts ($K{=}8$) per window with its own sampler (\cref{sec:supp:impl:infer,sec:supp:base:models}).
Best-of-8 then keeps the forecast with the lowest window MPJPE $\mathrm{P}[e]$ of \cref{eq:supp:base:metrics}, and this forecast supplies all four metrics of the window (Sec.~5).
In contrast, the single forecast ($K{=}1$) comes from a separate run with one forecast per window and therefore involves no selection (\cref{sec:supp:impl:infer}).
Tabs.~4 and~5 of the main paper report this readout only for HArMo, its ablation variants and EMPIRE, while Tabs.~2 and~3 are best-of-8 for every method.

\paragraph{Hand travel.}
The hand travel of a window averages the distance of each ground-truth joint from its position at $t{=}0$ over the 21 joints of both hands and the annotated future frames of the window.
The bin edges at 50, 100 and 150\,mm give the four bins of Tab.~3 of the main paper, which together hold all 6,805 EgoDex test windows.
Since the bins depend only on the ground truth, all methods share them, and each gap is the difference of the mean best-of-8 MPJPE of two models within one bin.

\paragraph{Inference time.}
Each time of Sec.~5.1 is the end-to-end wall-clock time of one test window on the same A100 GPU.
For each window, the GPU generates the complete best-of-8 forecast, including preprocessing, model inference and the decoding to MANO joints.
Within this time, HArMo runs the Step Writer once, and the Keypose Head and the Motion Decoder then give all eight forecasts (Sec.~3.3).
In contrast, Being-H0 decodes its motion tokens autoregressively with its official inference~\cite{luo2025beingh0}.

\providecommand{\MID}{\textsc{mid}}
\providecommand{\END}{\textsc{end}}

\section{Qualitative Results}
\label{sec:supp:qual}

\begin{figure*}[t]
\centering
\includegraphics[width=\textwidth]{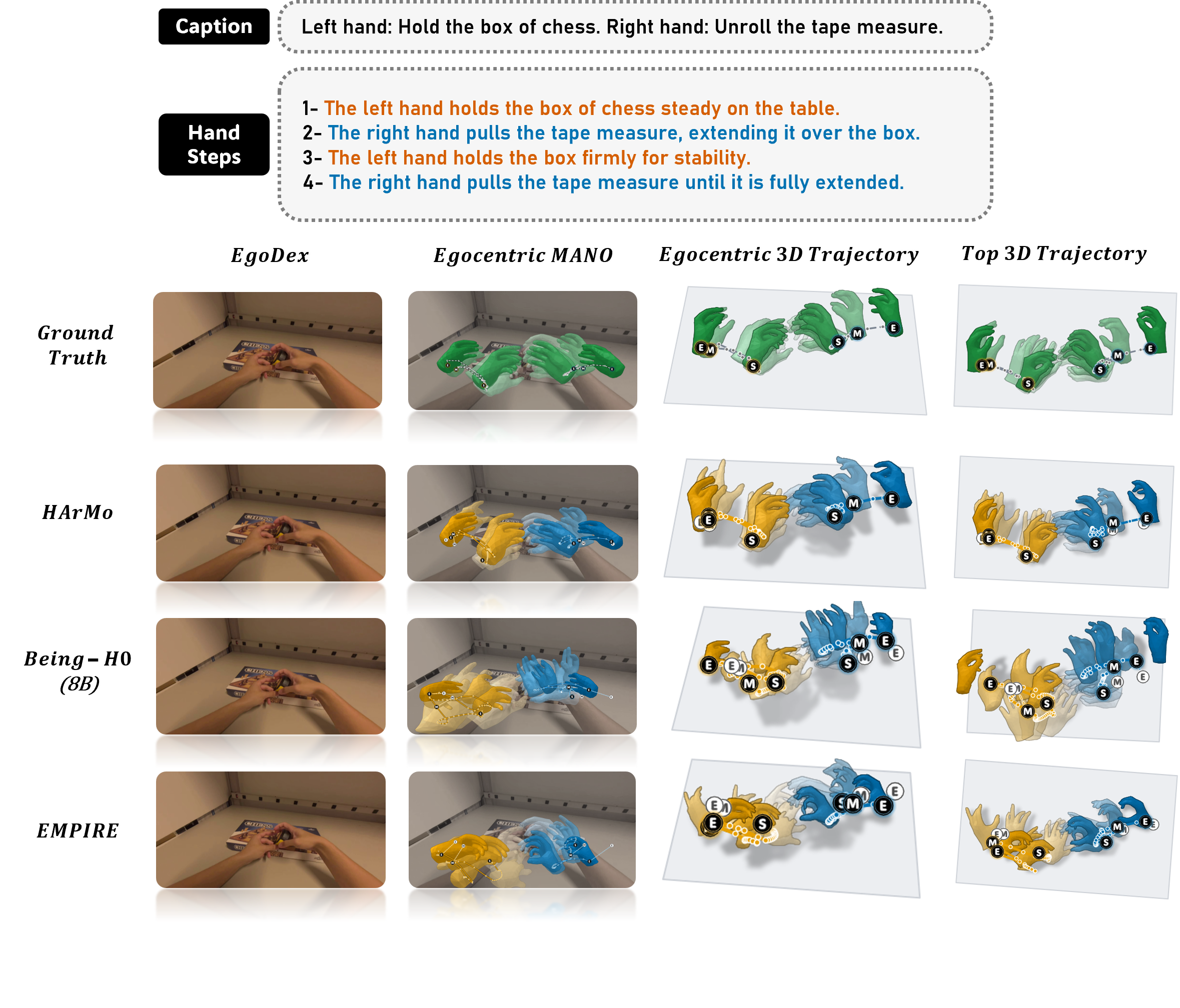}
\caption{Qualitative comparison on the third window ($k{=}2$) of the EgoDex test episode \texttt{measure\_objects/3}. The top panels give the caption $\ell$ that every method receives and the hand steps, with each step in the color of its hand. The columns show the input frame $\mathcal{I}$, the MANO hands drawn over this frame, a 3D view from behind the wearer and a top view. The ground-truth row draws both hands in green, while the rows of the best-of-8 forecasts of HArMo, Being-H0-8B and EMPIRE draw the left hand in orange and the right hand in blue. Lighter hands mark earlier poses, and small dots mark the wrist at each of the 50 targets. Black badges S, M and E mark the wrist at $t{=}0$ and at the \MID{} and \END{} goal frames, and white badges in the forecast rows mark the ground-truth wrist at the same frames.}
\label{fig:supp:qual:measure}
\end{figure*}

\begin{figure*}[t]
\centering
\includegraphics[width=\textwidth]{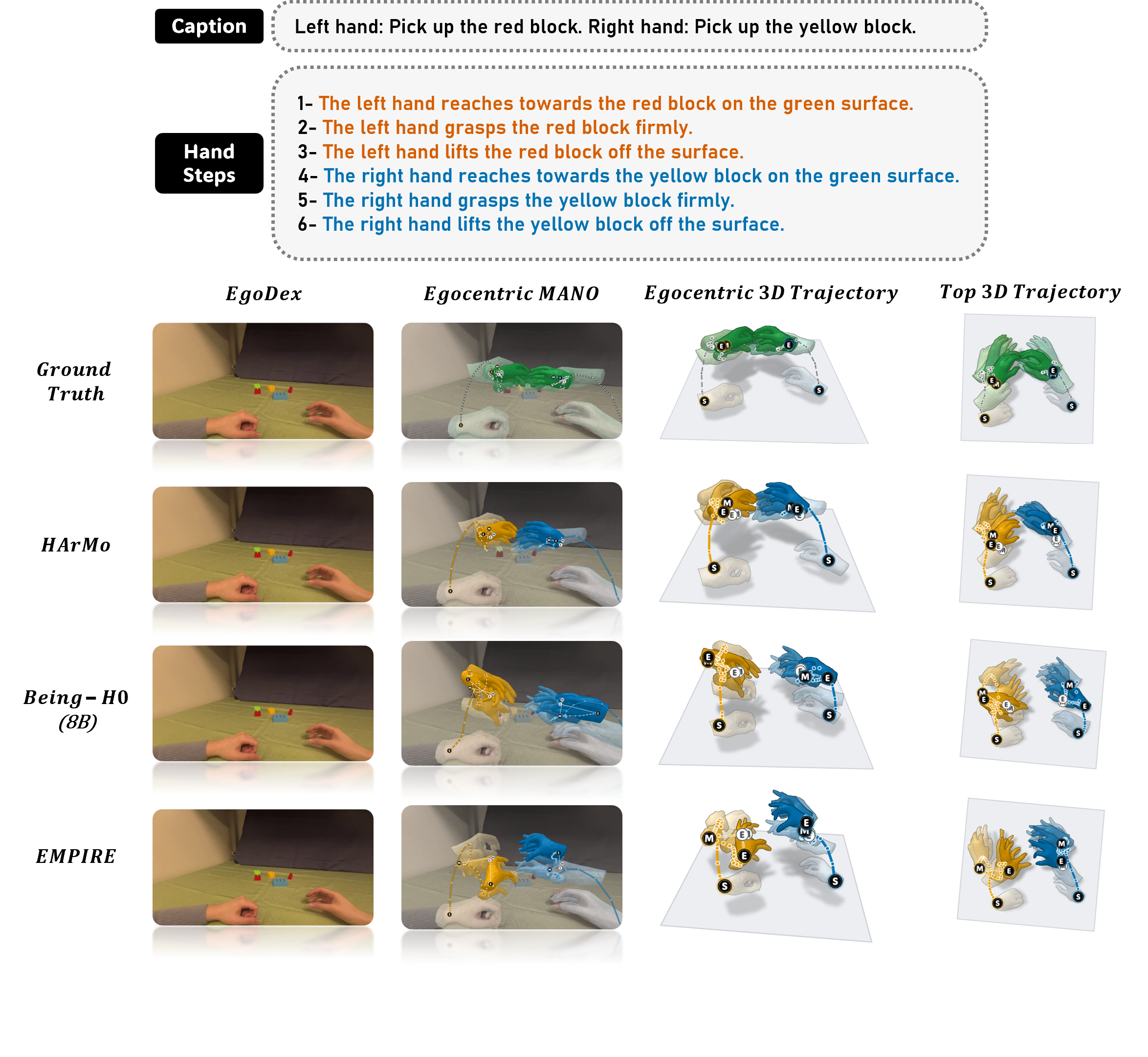}
\caption{Qualitative comparison on the first window ($k{=}0$) of the EgoDex test episode \texttt{assemble\_disassemble\_legos/10}, an episode that also appears in \cref{fig:supp:closure,fig:supp:keypose,fig:supp:motion}. The panels, rows, hand colors and badges follow \cref{fig:supp:qual:measure}, and the top panel again gives the hand steps.}
\label{fig:supp:qual:legos}
\end{figure*}

\begin{figure*}[t]
\centering
\includegraphics[width=\textwidth]{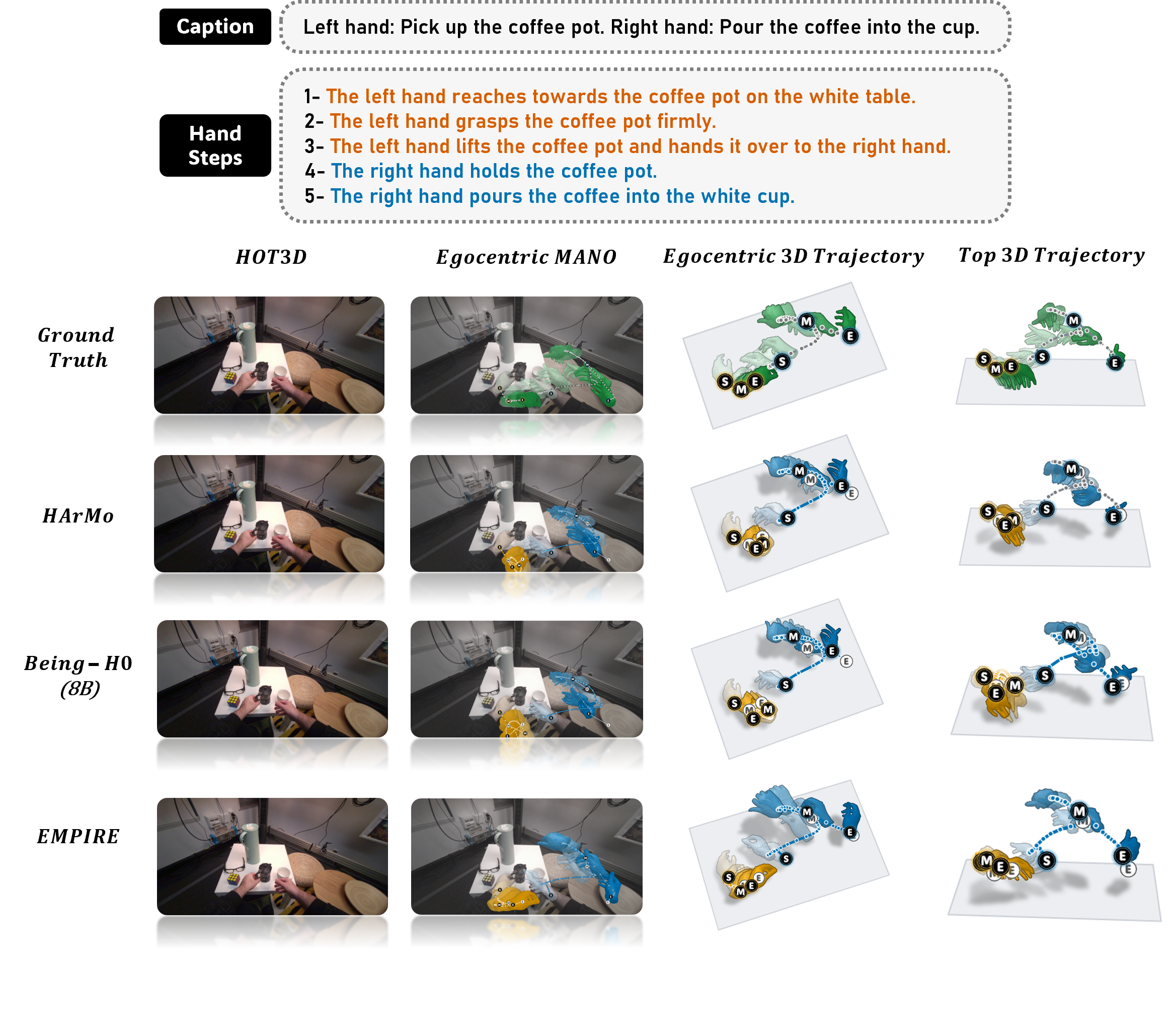}
\caption{Zero-shot qualitative comparison on a HOT3D test window, rendered in the virtual pinhole view of \cref{sec:supp:data:views}. The panels, rows, hand colors and badges follow \cref{fig:supp:qual:measure}, and all methods use their checkpoints without fine-tuning on HOT3D (\cref{sec:supp:base:eval}).}
\label{fig:supp:qual:hot3d}
\end{figure*}

This section presents qualitative examples that complement the main results of Sec.~5.1 of the main paper.
\Cref{fig:supp:qual:measure,fig:supp:qual:hot3d,fig:supp:qual:legos} show two EgoDex test windows and one zero-shot HOT3D window.
Each figure compares the ground truth with the best-of-8 forecasts of HArMo, Being-H0-8B and EMPIRE.

\paragraph{Examples.}
Each forecast row shows the best-of-8 forecast that Tab.~2 of the main paper scores, namely the forecast with the lowest window MPJPE among the eight (\cref{sec:supp:base:eval}).
All methods receive the same input frame $\mathcal{I}$ and the same caption $\ell$ of each window.
Moreover, the HOT3D window comes from a headset and scene that HArMo never sees in training, and all methods use their checkpoints without fine-tuning on HOT3D.

\paragraph{Views and badges.}
In each row, the first column shows the input frame $\mathcal{I}$, and the second column draws the MANO hands over a faded copy of this frame.
The two right columns show the same hands in a 3D view from behind the wearer and in a top view, after a rotation of the camera frame of $\mathcal{I}$ that makes gravity point down.
In addition, the ground-truth row shows the mean-shape MANO fit of \cref{sec:supp:data:mano}, which every metric uses.
The badges S, M and E mark the wrist at $t{=}0$ and at the goal frames $t^h_{\MID}$ and $t^h_{\END}$ of Sec.~3.3 of the main paper.
In the forecast rows, white badges mark the ground-truth wrist at the same frames, and the gap between the white and black E badges shows the wrist error at the frame that the Final MPJPE scores (\cref{eq:supp:base:metrics}).

\providecommand{\MID}{\textsc{mid}}
\providecommand{\END}{\textsc{end}}

\section{Limitations}
\label{sec:supp:limits}

This section discusses the limitations of HArMo and pairs each one with a direction to help address that.
These challenges fall into two groups, namely long horizons with ambiguous intent and occlusion with hands that leave the field of view.

\paragraph{Long horizons and intent.}
Everyday activities chain many manipulation steps, and HoloAssist recordings span several minutes of chained actions (Sec.~4 of the main paper).
Therefore, forecasts over such long horizons remain difficult since uncertainty grows with time and later steps depend on how earlier ones end.
Moreover, one frame can lead to several plausible futures~\cite{li2026vitra}, and even with a caption it may leave open when each hand moves, how it grasps and where it places an object.
In that case, past context and gaze~\cite{ma2026gaze2hoi} carry further cues, and Sec.~6 of the main paper considers longer horizons as future work.

\begin{figure*}[t]
\centering
\includegraphics[width=\textwidth]{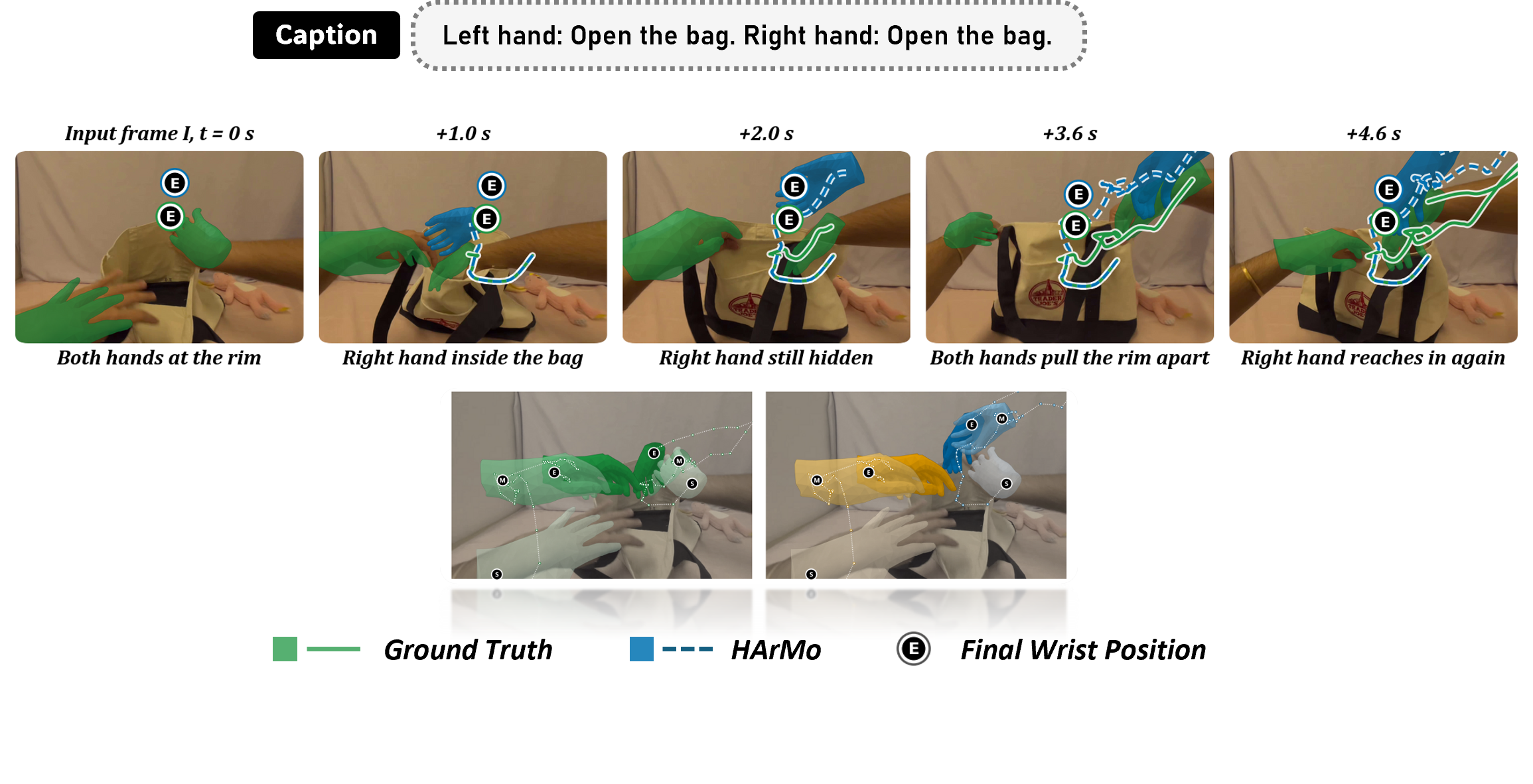}
\caption{Failure case under heavy hand-object occlusion on an EgoDex test window.
The top panel shows the input frame $\mathcal{I}$ and four later frames with the ground-truth hands in green, a forecast of the right hand in blue and the final wrist positions (E).
While the real right hand is hidden inside the bag, the forecast stays above the rim and then grips the rim instead of reaching in again.
The bottom panel shows the S, M and E keyposes of the ground truth (left) and of the forecast (right) on $\mathcal{I}$.}
\label{fig:supp:failures}
\end{figure*}

\paragraph{Occlusion and field of view.}
Heavy hand-object and hand-hand occlusion hides fingers and grasped objects in the input frame~\cite{zhou2026megohand}, which makes the current grasp and the next contact hard to read.
In addition, hands often leave the field of view of a headset, and a single frame then cannot show where they go~\cite{hatano2025egoh4} as shown in \cref{fig:supp:failures}.
One suggestion is considering past frames and ego-body pose~\cite{hatano2025egoh4} since both offer complementary cues for both cases and can track hands that the current frame hides.

\section*{LLM Usage Statement}
We used an LLM-based assistant (Claude Code by Anthropic) to draft and proofread the text, to check and debug our code and to help implement parts of the data annotation pipeline.
The research idea, the method, the objectives and the structure of the paper were designed by the authors from scratch.
Furthermore, the authors selected and read the related literature themselves and verified every citation against its original source.
The assistant generated no research ideas, experimental results, data or annotations.
In contrast, the Step Writer (RynnBrain-4B) is a component of the method, and the two vision-language models that write and verify the captions and hand steps (Qwen3-VL-32B and Gemma~4 31B) belong to its data preparation.
Finally, the authors reviewed every change, take full responsibility for the entire submission and list no assistant as an author.

\end{document}